\pdfoutput=1
\documentclass{article}
\usepackage[T1]{fontenc}
\usepackage{arxiv}
\usepackage{microtype}
\usepackage{amsmath,amssymb}
\usepackage{graphicx}
\usepackage{booktabs,tabularx,array}
\usepackage{xcolor}
\usepackage{placeins}
\usepackage{natbib}
\usepackage{caption}
\usepackage{hyperref}
\definecolor{linkblue}{rgb}{0,0.08,0.45}
\hypersetup{
  colorlinks=true, linkcolor=linkblue, citecolor=linkblue, urlcolor=linkblue, filecolor=linkblue,
  pdftitle={Making Self-Drafting Fast on a Hybrid Model: A Study of Uno on Qwen3.8-27B},
  pdfauthor={Li Wan, Wentao Lu, Jesse Clark},
  pdfkeywords={speculative decoding, self-drafting, hybrid models, inference systems},
}
\usepackage{tikz}
\usetikzlibrary{arrows.meta,positioning}
\usepackage{pgfplots}
\usepackage{pgfplotstable}
\usepgfplotslibrary{groupplots}
\pgfplotsset{compat=1.18}
\definecolor{placeholdergray}{RGB}{95,95,95}
\definecolor{placeholderline}{RGB}{180,185,190}
\definecolor{placeholderfill}{RGB}{248,249,250}

\newcommand{\uno}{\textsc{Uno}}
\newcommand{\dflash}{\textsc{DFlash2}}

\newcolumntype{Y}{>{\raggedright\arraybackslash}X}

\newcommand{\figureasset}[2]{%
  \IfFileExists{figures/#1.pdf}{%
    \includegraphics[width=\linewidth]{figures/#1.pdf}%
  }{\IfFileExists{figures/#1.png}{%
    \includegraphics[width=\linewidth]{figures/#1.png}%
  }{%
    \fcolorbox{placeholderline}{placeholderfill}{%
      \begin{minipage}[c][30mm][c]{\dimexpr\linewidth-2\fboxsep-2\fboxrule\relax}
        \centering\small #2\par\medskip
        {\footnotesize\color{placeholdergray}Results pending}
      \end{minipage}%
    }%
  }}%
}

\definecolor{licomment}{RGB}{200,30,30}

\newif\ifreviewtags
\reviewtagstrue

\title{Making Self-Drafting Fast on a Hybrid Model:\\
A Study of Uno on Qwen3.8-27B}
\renewcommand{\shorttitle}{Making Self-Drafting Fast on a Hybrid Model}
\author{%
  Li Wan\\
  Celeris\\
  San Francisco, CA\\
  \texttt{li@celeris.ai}
  \And
  Wentao Lu\\
  Celeris\\
  San Francisco, CA\\
  \texttt{toby@celeris.ai}
  \And
  Jesse Clark\\
  Celeris\\
  San Francisco, CA\\
  \texttt{jesse@celeris.ai}%
}
\date{}

\begin{document}
\maketitle
\begin{abstract}
Speculative decoding speeds up a large language model (LLM) by letting a drafter propose several tokens that the model then verifies in one pass.
\uno{} trains low-rank adapters (LoRA) so that the model drafts its own future tokens without a separate drafter, and it was demonstrated on a dense 8B model with full attention layers.
Hybrid models with a mixture of attention and recurrent layers are now widely used. However, their recurrent state breaks the training of \uno{}, which relies on attention masks.
We take \uno{}-style self-drafting to Qwen3.8-27B, a hybrid model with 48 Gated DeltaNet (GDN) and 16 attention layers.
Our hybrid-aware trainer handles the recurrent state of the GDN layers and trains 24 times as fast as a per-block loop. Our serving path in vLLM verifies the GDN layers without storing a state for every drafted token.
By training only its adapters, with one pass over 2 billion tokens, our full-depth drafter reaches a higher acceptance length than \dflash{}.
At the same block size, it commits 13\% more tokens per round, because it gets the first draft token right in 98.9\% of rounds against 83.1\%. To make it cheap to serve, we cut it to half depth with a learned linear map, merge its adapters into the weights and run it in low precision. We call this drafter \uno{}-Half. On one H200 with one request, greedy decoding and thinking on, \uno{}-Half is 9.6\% faster than \dflash{} as released and 3.6 times as fast as autoregressive (AR) decoding.
With more concurrent requests, \uno{}-Half's lead over \dflash{} as released disappears. Our profile of the draft pass shows why. The 32 layers of \uno{}-Half read four times as many weights as the 5 layers of \dflash{}, and every layer adds a cost beyond reading its weights.

\end{abstract}

\section{Introduction}
\label{sec:introduction}
Large language models (LLMs) have shown strong capability in many areas, including coding and mathematical problem solving~\citep{guo2025deepseekr1,yang2025qwen3}.
They generate text autoregressively (AR) where each round reads all of the model weights to produce a single token, so for a small batch decoding is limited by memory bandwidth rather than by compute, and it becomes more costly as reasoning models generate longer outputs.
Speculative decoding~\citep{leviathan2023speculative,chen2023accelerating} produces more tokens per round instead.
A drafter guesses several future tokens, and the AR model, acting as the verifier, checks all of them in a single forward pass, keeps the longest drafted prefix that it accepts and adds one token of its own.
Because a small-batch round is limited by memory bandwidth, checking several tokens costs little more than producing one.
Every drafter--verifier system therefore tries to (i)~increase the number of tokens committed per round, which we call the acceptance length $\tau$, and (ii)~reduce the cost of each draft--verify round.

Drafters differ in how they relate to the verifier.
A drafter can be a smaller model of the same family~\citep{leviathan2023speculative}, extra heads on the verifier~\citep{cai2024medusa}, or a small network that reads the verifier's hidden states, as in EAGLE~\citep{li2024eagle,li2025eagle3} and \dflash{}~\citep{chen2026dflash,inco2026dflash2}, which drafts a whole block of tokens at once with a small block-diffusion model.
It can also be the verifier itself, for example with some of its layers skipped~\citep{zhang2024draftverify,elhoushi2024layerskip}.
Depending on whether the drafter changes the verifier's output distribution, the system can be categorized into lossless and lossy systems. We focus on lossless systems, which keep the verifier's output distribution~\citep{leviathan2023speculative,chen2023accelerating}.
All our main throughput results use greedy decoding, in which the verifier always takes its most likely token.
In this setting, a lossless system commits only tokens that the verifier itself would choose~\citep{leviathan2023speculative}.

A recent work, \uno{}~\citep{sahoo2026uno}, drafts with the verifier itself, using discrete diffusion.
To convert an existing AR model, it adds low-rank adapters (LoRA)~\citep{hu2022lora} and trains only the adapters.
With the adapters off, the model is exactly the original AR model and serves as the verifier.
With the adapters on, the same model drafts a block of tokens in parallel.
Because the drafter reuses all of the verifier's weights and context and adds only the small adapters, it predicts many tokens accurately.
The authors release a model built on Qwen3-8B and report higher throughput than leading speculative decoding methods at every batch size. With a single request and a tree of drafts, it is 2.5 times as fast as the AR model. At the largest batch that fits on one H200, it is 1.6 times as fast.

Qwen3-8B is a relatively small, dense model with full attention in every layer.
We are more interested in how the \uno{} idea performs on a larger hybrid model, which is the kind that is now widely deployed.
We study Qwen3.8-27B~\citep{qwen2026qwen38}, which combines 16 attention layers with 48 Gated DeltaNet (GDN) layers~\citep{yang2025gdn}. It is also a target of \dflash{}~\citep{zlab2026qwen38dflash2}.
Our research question is whether \uno{}-style self-drafting keeps its high acceptance length on such a model, and when this gives a higher throughput.
This setting raises two problems that do not appear on a small dense model.
Firstly, \uno{} trains its drafter in a single pass that relies on attention masks, but a Gated DeltaNet layer carries a recurrent state that cannot be masked, so both training and drafting must handle this state explicitly.
Secondly, every draft pass now runs a 27B network, so each round costs much more than on a small model.
A higher acceptance length then no longer guarantees a higher throughput. Our first implementation of a full-depth drafter served about half of the throughput of \dflash{} with one request.

In this paper, we study both problems on Qwen3.8-27B.
We build a hybrid-aware trainer and serving path in vLLM, train a full-depth \uno{} drafter, and compare its throughput with \dflash{}, the model's own multi-token prediction (MTP) head and AR decoding under different numbers of concurrent requests.
The full-depth drafter has the highest acceptance length of all drafters, but its rounds are too long.
We therefore cut it to half depth. The half-depth drafter keeps half of the verifier's layers, replaces the rest with a learned linear map, merges its adapters into the weights and runs in low precision.
A profile of the draft pass then shows where the remaining time goes.
With one request, the resulting system is faster than \dflash{} as released. With more requests, the cost of its draft pass decides the throughput.
The main contributions of this paper are as follows.\footnote{The checkpoints of our drafters are on Hugging Face at \url{https://huggingface.co/collections/Celeris-AI/uno-on-qwen38-27b-6b23382ef52c855411cfa2db}, and our serving stack is on GitHub at \url{https://github.com/ai-celeris/vllm-uno}.}
\begin{enumerate}
  \item \textbf{A conversion of \uno{} to a large hybrid model.}
  We show why \uno{}'s training breaks on Gated DeltaNet layers and build a hybrid-aware trainer and serving path (Sections~\ref{sec:training} and~\ref{sec:serving}).
  With only its adapters and 2.0B training tokens, the full-depth drafter commits 13\% more tokens per round than \dflash{} at the same block size, because it gets the first draft token right in 98.9\% of rounds against 83.1\% (Section~\ref{sec:acceptance}).
  
  \item \textbf{\uno{}-Half drafter.}
  We propose a more efficient \uno{}-Half architecture that replaces half of the layers with a learned linear map. It keeps 84\% of the acceptance length as served, and with one request it needs less than a quarter of the draft time. We merge its adapters into the weights and serve it in low precision (Section~\ref{sec:cheap-draft}). With one request and thinking on, the resulting system is 9.6\% faster than \dflash{} as released (Section~\ref{sec:throughput}).
  
  \item \textbf{A throughput study under concurrency.}
  We profile the throughput of the drafters under different numbers of concurrent requests and find that a self-drafter is tied to the architecture of its verifier. The draft pass costs more as the model grows larger and the concurrency grows higher (Sections~\ref{sec:throughput} to~\ref{sec:eval-discussion}). The acceptance length should therefore not be the only target when designing such a system.
  
\end{enumerate}

The organization of the paper is as follows.
Section~\ref{sec:related} places our work among related methods.
Section~\ref{sec:background} introduces speculative decoding, its metrics, and the measurements that motivate our design.
Section~\ref{sec:system} presents the hybrid-aware training and the serving optimizations.
Section~\ref{sec:evaluation} reports the acceptance length, throughput and round cost of each system and discusses what limits a self-drafter on a large model, and Section~\ref{sec:conclusion} concludes the paper.

\begin{figure*}[t]
  \centering
  \resizebox{\linewidth}{!}{\definecolor{unoVer}{RGB}{0,114,178}
\definecolor{unoDrf}{RGB}{230,159,0}
\colorlet{unoVerFill}{unoVer!25}
\colorlet{unoDrfFill}{unoDrf!20}
\colorlet{unoDrfLine}{unoDrf!80!black}
\begin{tikzpicture}[
  x=1mm, y=1mm,
  font=\scriptsize,
  box/.style={rounded corners=1.2pt, line width=0.5pt, align=center,
    inner sep=1pt, font=\scriptsize},
  ver/.style={box, draw=unoVer, fill=unoVerFill},
  drf/.style={box, draw=unoDrfLine, fill=unoDrfFill},
  vdat/.style={box, draw=unoVer, fill=white},
  ddat/.style={box, draw=unoDrfLine, fill=white},
  scr/.style={box, draw=unoDrfLine, densely dashed, fill=white},
  neu/.style={box, draw=black!45, fill=white},
  cell/.style={box, draw=black!45, fill=white, inner sep=0.8pt},
  lbl/.style={inner sep=0.5pt, font=\scriptsize},
  ttl/.style={inner sep=0pt, anchor=north west, font=\footnotesize\bfseries},
  flow/.style={-{Latex[length=1.4mm,width=1.1mm]}, line width=0.5pt, draw=black!70},
  rd/.style={flow, draw=unoVer, densely dashed},
  wr/.style={flow, draw=unoVer, line width=0.9pt},
  dflow/.style={flow, draw=unoDrfLine, line width=0.7pt},
]
\node[ttl] at (0,0) {(a) Training};
\node[lbl, anchor=north] (aIn) at (28.75,0) {prompt + response};
\node[ver, anchor=north, text width=56.8mm, minimum height=6mm] (aTeacher) at (28.75,-5.5) {\textbf{Teacher pass}\\verifier, adapters off};
\node[vdat, anchor=north, text width=15.6mm, minimum height=9mm] (aKV) at (8.15,-15.5) {attention KV\\shared,\\read-only};
\node[vdat, anchor=north, text width=21.5mm, minimum height=9mm] (aRebuild) at (28.9,-15.5) {rebuild GDN state $S$\\at each block start\\(recurrence only)};
\node[vdat, anchor=north, text width=15.3mm, minimum height=9mm] (aP) at (49.5,-15.5) {teacher\\next-token\\distributions $p$};
\node[drf, anchor=north, text width=45.8mm, minimum height=12mm] (aStudent) at (23.25,-28) {\textbf{Student pass}, adapters on:\\$G$ noisy blocks in one forward\\attention: \uno{} mask over teacher KV\\GDN: each block starts from its own $S$};
\node[neu, anchor=north, text width=56.8mm, minimum height=4.6mm] (aLoss) at (28.75,-42.5) {\textbf{Loss}: position-weighted distance to $p$};
\draw[flow] (aIn.south) -- (aIn.south |- aTeacher.north);
\draw[flow] (aKV.north |- aTeacher.south) -- (aKV.north);
\draw[flow] (aRebuild.north |- aTeacher.south) -- node[lbl, right] {$k_t,v_t,\alpha_t,\beta_t$} (aRebuild.north);
\draw[flow] (aP.north |- aTeacher.south) -- (aP.north);
\draw[flow] (aKV.south) -- (aKV.south |- aStudent.north);
\draw[flow] (aRebuild.south) -- (aRebuild.south |- aStudent.north);
\draw[flow] (aStudent.south) -- (aStudent.south |- aLoss.north);
\draw[flow] (aP.south) -- (aP.south |- aLoss.north);
\draw[black!25, line width=0.4pt] (60,0) -- (60,-47.1);
\node[ttl] at (62.5,0) {(b) One serving round};
\node[lbl, anchor=north east] (lgDText) at (170,-0.3) {drafter};
\node[drf, anchor=east, minimum width=3mm, minimum height=2mm, inner sep=0pt] (lgD) at ([xshift=-0.6mm]lgDText.west) {};
\node[lbl, anchor=east] (lgVText) at ([xshift=-3mm]lgD.west) {verifier: bf16 weights, committed state};
\node[ver, anchor=east, minimum width=3mm, minimum height=2mm, inner sep=0pt] (lgV) at ([xshift=-0.6mm]lgVText.west) {};
\node[ver, anchor=north west, text width=106.8mm, minimum height=5mm] (bState) at (62.5,-4.5) {\textbf{Committed verifier state}:\enspace KV cache (16 attention layers)\enspace+\enspace GDN state (48 layers)};
\node[drf, anchor=north west, minimum width=43mm, minimum height=25.5mm] (bDrafter) at (62.5,-14.5) {};
\node[lbl, anchor=north] at (84,-15.2) {\textbf{Drafter}: int4 / 8-bit, merged, no adapter};
\node[lbl, anchor=north, align=center] at (84,-18.4) {input, $K$ rows:\\$[$last committed token$,z,\dots,z]$};
\node[ddat, anchor=north west, minimum height=6mm] (bL0) at (63.7,-25) {layers\\0--3};
\node[ddat, minimum height=6mm, right=2.9mm of bL0] (bBridge) {learned\\bridge};
\node[ddat, minimum height=6mm, right=2.9mm of bBridge] (bL36) {layers\\36--63};
\node[ddat, minimum height=6mm, right=2.9mm of bL36] (bHead) {fp8 copy\\of head};
\draw[flow] (bL0) -- (bBridge);
\draw[flow] (bBridge) -- (bL36);
\draw[flow] (bL36) -- (bHead);
\node[lbl, anchor=north] at ([yshift=-0.3mm]bBridge.south) {$\hat h_{36}=h_4+h_4W+c$};
\node[scr, anchor=north, minimum height=3.6mm] (bScratch) at (84,-35) {GDN writes: private scratch block only};
\node[ver, anchor=north west, text width=28.9mm, minimum height=25.5mm] (bVerifier) at (114.5,-14.5) {\textbf{Verifier}: bf16, all 64 layers\\[2pt]rows: last committed token\\+ $K$ drafted tokens\\+ second-choice leaves at\\first 8 positions if $n\le 2$\\[2pt]GDN: state-free};
\node[ver, anchor=north west, text width=21.7mm, minimum height=25.5mm] (bCommit) at (147.6,-14.5) {\textbf{Commit}\\[2pt]accept the longest\\agreeing prefix\\+ 1 verifier token;\\advance GDN state\\over accepted tokens\\only; truncate KV};
\draw[rd] (84,-9.5) -- node[lbl, right] {read-only} (84,-14.5);
\draw[rd] (bVerifier.north |- bState.south) -- node[lbl, right] {reads} (bVerifier.north);
\draw[wr] (bCommit.north) -- node[lbl, right] {write} (bCommit.north |- bState.south);
\draw[dflow] (bDrafter.east |- bHead.east) -- node[lbl, above, align=center] {$K$\\drafted\\tokens} (bVerifier.west |- bHead.east);
\draw[flow] (bVerifier.east |- bHead.east) -- (bCommit.west |- bHead.east);
\node[neu, anchor=north west, minimum width=107.5mm, minimum height=4.6mm] (bBudget) at (62.5,-42.5) {};
\node[lbl, anchor=west] (bBudgetText) at ([xshift=1mm]bBudget.west) {\textbf{Speculation budget} by active requests $n$:};
\node[cell, right=1.5mm of bBudgetText] (bB1) {1--2: 16 tokens + 8 leaves};
\node[cell, right=1.5mm of bB1] (bB2) {3--8: 7};
\node[cell, right=1.5mm of bB2] (bB3) {9--16: 6};
\node[cell, right=1.5mm of bB3] (bB4) {17+: 4};
\end{tikzpicture}}%
  \caption{Overview of the system. Panel~(a) shows how the full-depth drafter is trained. One teacher pass saves the attention KV cache and the GDN inputs, and the GDN states rebuilt at each block start let one student pass train many noisy blocks at once. Panel~(b) shows one serving round of the deployed system, whose drafter is a stand-alone int4 or 8-bit network built from 32 verifier layers that reads the verifier's committed KV cache and GDN state. The bf16 verifier is unchanged, and the drafter never writes committed state. Only the commit step updates it with the accepted tokens.}
  \label{fig:method}
\end{figure*}
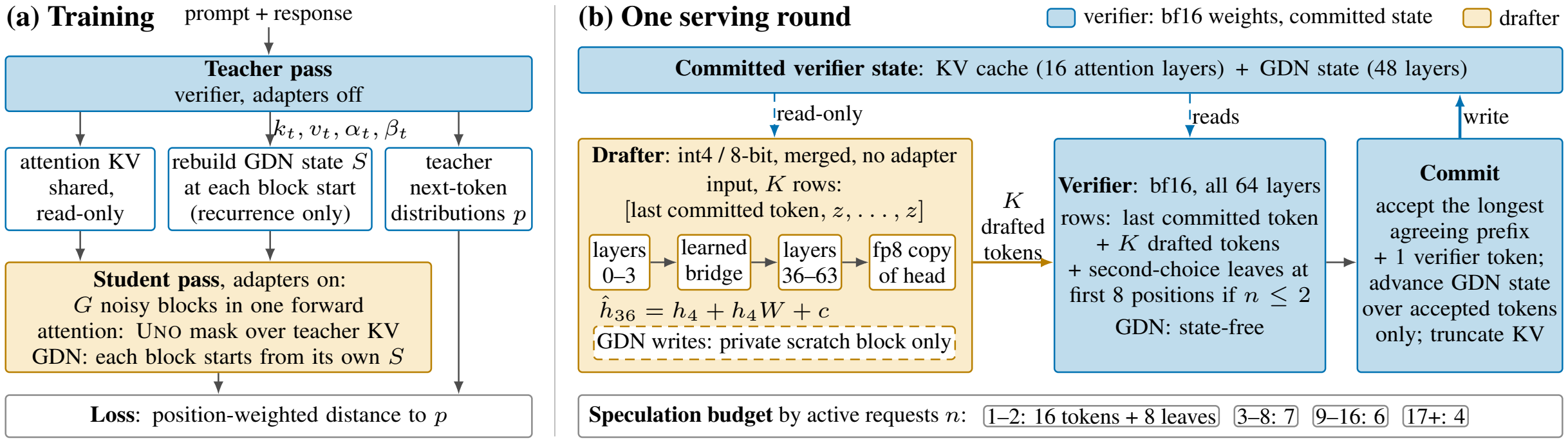

\section{Related Work}
\label{sec:related}

In this section, we first place our drafter among the families of speculative decoding methods.
We then review drafting with part of the verifier, low-precision drafters, speculative decoding under concurrent requests, and state how our work differs from each.

\paragraph{Speculative decoding.}
Depending on how the drafter relates to the verifier, speculative decoding methods can be categorized into four families.
(i)~Vanilla speculative decoding~\citep{leviathan2023speculative,chen2023accelerating} uses a separate, smaller model of the same family as the drafter, for example a 1B model for a 70B verifier.
(ii)~Self-drafters draft with the verifier itself, so no separate draft model is needed.
Medusa~\citep{cai2024medusa} adds decoding heads to the verifier that predict the next few positions in parallel.
Similarly, multi-token prediction (MTP) heads are trained with the model to predict future tokens~\citep{gloeckle2024multitoken,deepseek2024v3}.
Qwen3.8-27B has such a head, and we use it as a baseline.
(iii)~Drafters of the EAGLE family~\citep{li2024eagle,li2025eagle3} are small networks that read the verifier's hidden states.
By reusing the verifier's features, EAGLE achieves better results than vanilla speculative decoding and makes LLaMA2-Chat 70B 2.7 to 3.5 times faster than AR decoding.
\dflash{}~\citep{chen2026dflash,inco2026dflash2} also belongs to this family.
It is a small block-diffusion model conditioned on features from selected verifier layers, but different from EAGLE, which drafts one token per pass, it drafts a whole block in one parallel pass.
ReaDy~\citep{sun2026ready} also targets Qwen3.8-27B and lets a small drafter read the committed GDN state through a learned low-rank reader.
(iv)~Lookahead decoding~\citep{fu2024lookahead} needs no draft model at all.
It generates candidate n-grams with Jacobi iterations of the model itself and verifies them in the same pass, so it needs no extra model or training, but its speedup is smaller, up to 1.8 times on MT-Bench.

\uno{}~\citep{sahoo2026uno} falls into family~(ii).
It converts an AR model into a drafter by adding LoRA adapters and training only the adapters.
With the adapters on, the model drafts a block of tokens in one pass, and with the adapters off, it is exactly the original verifier.
Different from Medusa, whose heads read only the verifier's last hidden state, \uno{} runs the whole verifier with its adapters to draft, so it reuses all of the verifier's weights and context.
Our work follows the \uno{} architecture and extends it to Qwen3.8-27B, a hybrid model, so our full-depth drafter still falls into family~(ii).
However, on this model the full-depth draft pass is too slow.
We therefore cut the drafter to half of the verifier's layers, merge its adapters and quantize it.
The result is still a self-drafter. Its 32 layers come from the verifier and read the verifier's committed KV cache and GDN state, as in the layer-skipping drafters below.
\dflash{}, in contrast, is a separate network with 5 layers, so our draft pass costs more.

\paragraph{Drafting with part of the verifier.}
Drafting with part of the verifier is also a well-studied topic, and it is how our half-depth drafter reduces the cost of the full-depth one.
Draft \& Verify~\citep{zhang2024draftverify} skips intermediate layers chosen offline, and SWIFT~\citep{xia2025swift} chooses them during inference.
Both need no training, but they draft one token per pass.
LayerSkip~\citep{elhoushi2024layerskip} trains the whole model with layer dropout and an early-exit loss, which changes the verifier's weights.
Kangaroo~\citep{liu2024kangaroo} keeps the model frozen and trains a small adapter on its first layers, but it also drafts one token at a time.
S3D~\citep{zhong2024s3d} is closest to our half-depth drafter.
It skips middle layers for the draft tokens, reuses the states that the full verifier computed, and predicts several tokens in one pass.
Our drafter differs from S3D in two ways.
Firstly, it replaces the skipped span with a trained linear map, as ReplaceMe~\citep{shopkhoev2025replaceme} does for pruning, and it is trained with the \uno{} recipe, which keeps the verifier frozen.
Secondly, it does not share the verifier's weights but is served as a separate, quantized network, which costs memory but makes each draft pass cheaper.
In sequential hybrid models, \citet{borobia2026component} find that skipping whole layers works far better than drafting with one type of component, and our choice of layers also agrees with studies of layer pruning~\citep{gromov2025unreasonable,men2024shortgpt}.

\paragraph{Low-precision drafters.}
When the drafter is large, reading its weights at full precision makes each draft pass slow, so the drafter can be quantized to make drafting faster.
QuantSpec~\citep{tiwari2025quantspec} drafts with the verifier itself in 4-bit weights and a 4-bit KV cache for long contexts, and ML-SpecQD~\citep{georganas2025mlspecqd} drafts with a quantized copy of the verifier.
We adopt this idea for our half-depth drafter, which keeps 32 of the verifier's 64 layers and is too large to draft quickly in bf16.
Different from these works, which quantize the whole verifier to draft, we quantize only the half-depth drafter, with GPTQ~\citep{frantar2023gptq}, and change its precision with the load.
With up to 4 requests, it runs in int4 with Marlin kernels~\citep{frantar2024marlin}.
With more requests, their advantage over 8-bit kernels ends, so we switch to an 8-bit copy.

\paragraph{Speculation under concurrency.}
At large batches, a forward pass is compute-bound, and the benefit of speculative decoding shrinks.
MagicDec~\citep{sadhukhan2024magicdec} finds that with long contexts speculation still pays at large batches, because reading the KV cache then dominates.
Our timing prompts have at most 3,513 tokens, so our results are in the short-context regime.
Several works adapt the number of drafted tokens to the load.
TurboSpec~\citep{liu2024turbospec} adapts it from runtime measurements to improve goodput, EAGLE-4~\citep{eagle2026eagle4} adapts its drafting to the batch size and the hardware, and TableTune~\citep{malvankar2026tabletune} measures and corrects the hand-written tables in vLLM that set it by the number of active requests.
We also use such tables, but we focus on whether a large self-drafter, served with its own serving path, can be faster than a dedicated small drafter at each load.
\citet{liu2026illusion} find in vLLM that the verify pass takes most of a round, and this holds for our system too.
In our system, however, the state-free verification makes the verify pass of \uno{}-Half shorter than the stock verify pass of \dflash{}, so what separates the two systems is the draft pass.
RecGuide~\citep{wei2026recguide} finds a similar limit for self-drafters that run the full model, such as Nemotron-Labs-Diffusion~\citep{fu2026nemotron}, and eases it by adapting the draft and verify budgets at run time.
We instead cut the drafter itself to half depth.
To the best of our knowledge, converting an existing hybrid model into a \uno{}-style self-drafter, and comparing it with a dedicated block drafter under concurrent requests, has not been studied.

\section{Background and Motivation} 
\label{sec:background}
In this section, we introduce the two metrics that decide the speed of speculative decoding (Section~\ref{sec:specdec}), describe how \uno{} drafts (Section~\ref{sec:uno-round}), and present the observations that motivate this paper (Section~\ref{sec:characterization}).

\subsection{Autoregressive and Speculative Decoding}
\label{sec:specdec}
We start with an example.
Assume that the text so far is ``I have a cat'' and that ``cat'' is the last committed token.
The verifier produced ``cat'' at the end of the previous round, so it is already part of the output and cannot be wrong, but the verifier has not yet run a forward pass over it.
An AR model produces the following tokens one at a time, with one forward pass per token.
In speculative decoding, the drafter uses the earlier text, starts from ``cat'', and predicts several following tokens in one pass, for example ``sitting on a bed''.
The verifier then runs one forward pass over ``cat sitting on a bed'' and predicts its own next token after every position.
It agrees with ``sitting'', ``on'' and ``a'', but predicts ``chair'' instead of ``bed''.
The round therefore commits ``sitting on a chair'', including three accepted draft tokens and one token of the verifier's own, often called the bonus token.
This token, ``chair'', is the last committed token of the next round, in the same role as ``cat''.
Instead of four forward passes, one for each token, the round needs one draft pass and one verify pass.
Every committed token is one that the verifier predicts itself, so the output is the verifier's own greedy output.

In general, the drafter proposes $K$ tokens after the last committed token, and the verifier processes these $K+1$ tokens in one pass.
It accepts the longest prefix of $A$ draft tokens that matches its own predictions and adds one token of its own, so each round commits $A+1$ tokens, between $1$ and $K+1$.
In the example, $K=4$ and $A=3$.
We call each token that a forward pass processes a row, since it forms one row of the input to every weight matrix. A chain of $K$ draft tokens therefore takes $K+1$ rows per request in the verify pass, five in the example.

The first metric that decides the speed is the number of tokens committed per round, which we call the acceptance length $\tau$.
It counts the accepted draft tokens and the verifier's own token, but not the last committed token, which was counted in the previous round.
In the example, it is four.
Over a set of requests, we pool the counts:
\begin{equation}
  \tau=\frac{\sum_i N_i}{\sum_i R_i},
  \label{eq:tau}
\end{equation}
where $N_i$ is the number of tokens committed for request $i$ and $R_i$ is its number of rounds.
A draft token can only be accepted if every earlier draft token is accepted, so $\tau$ also decomposes by draft position:
\begin{equation}
  \tau=1+\sum_{j=1}^{K}a_j,\qquad a_j=\Pr(A\geq j),
  \label{eq:survival}
\end{equation}
where $a_j$ is the share of rounds that accept the $j$-th draft token.
We write $d_1=a_1$ for the acceptance of the first draft token.
If the first draft token is rejected, no later draft token counts, so $d_1$ limits every later term.
Equation~\eqref{eq:survival} holds when the draft is a single chain of tokens.

The second metric is the time $c$ of one round, which covers the draft pass, the verify pass and the work between them, such as committing the accepted tokens.
The throughput is
\begin{equation}
  Q\approx\frac{n\,\tau}{c},\qquad c=c_{\mathrm{draft}}+c_{\mathrm{verify}}+c_{\mathrm{other}},
  \label{eq:cost}
\end{equation}
where $n$ is the number of concurrent requests and $c$ is the mean round time over the same rounds as $\tau$.
The round time $c$ grows with $n$ and $K$, because the verify pass processes $n(K+1)$ rows.
While the verify pass is limited by reading the weights, extra rows cost almost nothing. Once it becomes compute-bound, every extra row costs time.
We use Eq.~\eqref{eq:cost} to explain the results, and we measure the end-to-end throughput directly.

\subsection{Speculative Decoding with \uno{}}
\label{sec:uno-round}
\uno{}~\citep{sahoo2026uno} drafts with the verifier itself, extended with LoRA adapters~\citep{hu2022lora}.
In each round, the drafter reads the last committed token followed by $K-1$ random placeholder tokens, and predicts all $K$ draft tokens in one parallel forward pass, without iterative denoising.
The adapters are on for the placeholder rows and off for the first row.
Without the adapters, the first row is exactly the verifier, so the first draft token is the token that the verifier itself predicts next.
In the example above, the drafter predicts ``sitting'' from the row of ``cat'' with the adapters off, so the verifier accepts it unless the two passes differ numerically.
The first draft token is therefore almost always correct. In bf16, $d_1$ is about $0.99$.
We count this token in $\tau$, as the original \uno{} does.
\dflash{} also drafts a block in one parallel pass, but with a small separate drafter, so its first draft token is a prediction like the others.
We call our full-depth \uno{} drafter for Qwen3.8-27B \uno{}-Full.
On the 1,055 prompts of Section~\ref{sec:evaluation} with thinking on and the same block size of 7, its first draft token in bf16 is accepted in 98.9\% of rounds, against 83.1\% for \dflash{}.

\begin{figure}[t]
  \centering
  \definecolor{unoDrf}{RGB}{230,159,0}
\colorlet{unoDrfLine}{unoDrf!80!black}
\pgfplotsset{
  unoK16/.style={draw=unoDrfLine, mark=*, mark options={fill=unoDrf, draw=unoDrfLine}},
  unoK7/.style={draw=unoDrfLine, densely dashed, mark=triangle*, mark size=1.6pt,
    mark options={solid, fill=white, draw=unoDrfLine}},
  dfK7/.style={draw=black!60, mark=square*, mark size=1.1pt,
    mark options={fill=black!60, draw=black!60}}
}
\begin{tikzpicture}
\begin{groupplot}[
  group style={group size=2 by 1, horizontal sep=16mm},
  scale only axis, width=58mm, height=36mm,%
  xmin=0.5, xmax=16.5, xtick={1,4,8,12,16},
  xlabel={draft position $j$},
  tick label style={font=\scriptsize},
  label style={font=\scriptsize},
  title style={font=\scriptsize, yshift=-1mm},
  tick align=outside, tick pos=left,
  grid=major, grid style={black!10},
  every axis plot/.append style={line width=0.7pt, mark size=1.2pt},
]
\nextgroupplot[
  title={(a) accepted share $a_j$},
  ymin=0, ymax=1.02, ytick={0,0.25,0.5,0.75,1}, yticklabels={0,,0.5,,1},
  legend style={at={(0.98,0.98)}, anchor=north east, font=\scriptsize,
    draw=black!30, fill=white, inner sep=1pt, row sep=-1pt},
  legend cell align=left,
]
\addplot[unoK16] coordinates {(1,0.987) (2,0.748) (3,0.579) (4,0.449) (5,0.357) (6,0.289) (7,0.239) (8,0.203) (9,0.172) (10,0.147) (11,0.129) (12,0.113) (13,0.100) (14,0.089) (15,0.080) (16,0.070)};
\addlegendentry{\uno{}-Full, $K{=}16$}
\addplot[unoK7] coordinates {(1,0.989) (2,0.774) (3,0.618) (4,0.495) (5,0.407) (6,0.340) (7,0.290)};
\addlegendentry{\uno{}-Full, $K{=}7$}
\addplot[dfK7] coordinates {(1,0.831) (2,0.668) (3,0.538) (4,0.432) (5,0.352) (6,0.291) (7,0.242)};
\addlegendentry{\dflash{}, $K{=}7$}
\nextgroupplot[
  title={(b) conditional $a_j/a_{j-1}$},
  ymin=0.70, ymax=1.00, ytick={0.7,0.8,0.9,1.0},
  yticklabel style={/pgf/number format/fixed, /pgf/number format/precision=1,
    /pgf/number format/fixed zerofill},
]
\addplot[unoK16] coordinates {(1,0.987) (2,0.758) (3,0.774) (4,0.776) (5,0.793) (6,0.810) (7,0.827) (8,0.848) (9,0.848) (10,0.857) (11,0.878) (12,0.878) (13,0.884) (14,0.884) (15,0.896) (16,0.884)};
\addplot[unoK7] coordinates {(1,0.989) (2,0.783) (3,0.798) (4,0.801) (5,0.822) (6,0.837) (7,0.852)};
\addplot[dfK7] coordinates {(1,0.831) (2,0.804) (3,0.805) (4,0.803) (5,0.816) (6,0.827) (7,0.832)};
\end{groupplot}
\end{tikzpicture}
  \caption{Acceptance by draft position on the 1,055 prompts (H200, at most 256 generated tokens with EOS honored, thinking on), for \uno{}-Full and \dflash{}, both in bf16 and verifying a chain. (a)~Share of rounds that accept the $j$-th draft token. (b)~Conditional acceptance, with $a_0=1$, so that $j=1$ shows $d_1$. At the same block size of 7, after the first position, \uno{}-Full and \dflash{} accept each further token at nearly the same rate.}
  \label{fig:survival}
\end{figure}
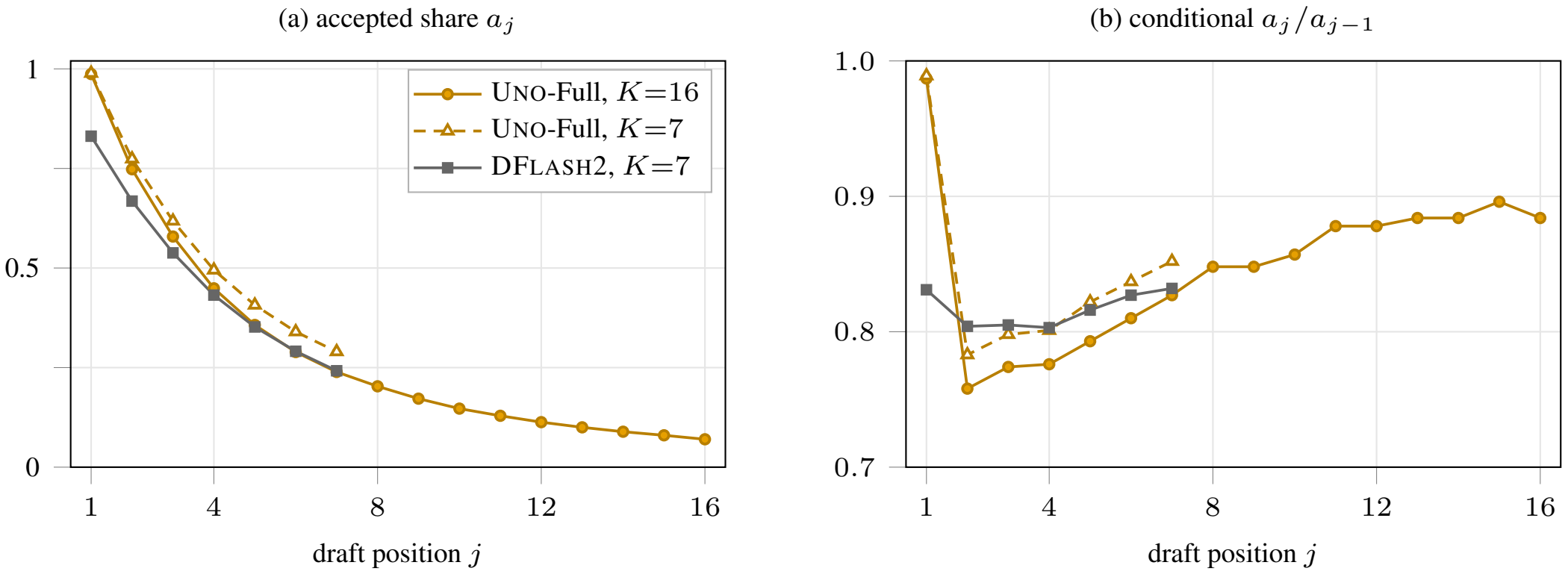

Figure~\ref{fig:survival} shows where this advantage comes from.
At the same block size of 7, \uno{}-Full commits 4.91 tokens per round against 4.35 for \dflash{}.
After the first position, however, the two drafters accept each further draft token at nearly the same rate, given that the earlier ones were accepted. Their conditional acceptance $a_j/a_{j-1}$ differs by at most 0.02 at every later position.
If the first draft token of \uno{}-Full had the acceptance of \dflash{}, Eq.~\eqref{eq:survival} would give 4.29 tokens per round.
At a matched block size, the lead therefore comes from the first draft token.
With one request, \uno{}-Full also uses a block of 16, which raises $\tau$ from 4.91 to 5.75, but this part of the lead disappears when the block has to shrink at higher concurrency.
The first token is not free in time. To produce it, the drafter runs every layer of the verifier.

\subsection{Motivation}
\label{sec:characterization}
We are mainly motivated by two observations.
Firstly, the original \uno{} measures throughput for Qwen3-8B in its Nano-vLLM implementation~\citep{yu2025nanovllm}, which supports only dense models with full attention in every layer.
Its throughput test also uses random input tokens and fixes the average number of accepted tokens per step to the value measured on its benchmarks, so throughput and acceptance are measured separately.
It is unclear how the design behaves on a larger hybrid model served by a production engine.
We therefore study Qwen3.8-27B, a hybrid model, and serve it in vLLM~\citep{kwon2023vllm}.

Secondly, on Qwen3.8-27B, the round cost limits throughput instead of acceptance length.
In bf16, our full-depth drafter commits 5.75 tokens per round against 4.35 for \dflash{} (Table~\ref{tab:anchor}), but every draft pass runs all 64 layers of the verifier.
Our first vLLM implementation of a full-depth drafter in bf16, on 48 prompts with EOS ignored, served 113 tokens/s with one request, about half of the 221 tokens/s of \dflash{} on the same build.
With the serving path of Section~\ref{sec:serving}, it still reaches only 159 tokens/s, against 215 for \dflash{} as released (Table~\ref{tab:h200-throughput}).
Its draft pass alone takes 19.1\,ms of a 35.5\,ms round (Table~\ref{tab:roundcost}).
Motivated by these two observations, this paper focuses on a \uno{}-style drafter--verifier system for Qwen3.8-27B that aims to achieve a high acceptance length and a low round time, and thus a high overall throughput.

\section{Methodology}
\label{sec:system}
In this section, we describe how we train a \uno{} drafter for Qwen3.8-27B (Section~\ref{sec:training}), how we serve it in vLLM (Section~\ref{sec:serving}), and how we make the drafter lighter while keeping a high $\tau$ (Sections~\ref{sec:cheap-draft} and~\ref{sec:budget}).
Figure~\ref{fig:method} gives an overview of the final system.

\subsection{Training \uno{} on a Hybrid Model}
\label{sec:training}
\paragraph{Trainer.}
The original \uno{} trains its drafter in a single pass~\citep{sahoo2026uno}.
Each training sequence is written twice. The clean copy provides the ground truth. In the noisy copy, every response token is replaced by a random token.
The noisy copy is split into blocks of $K$ tokens, and the two copies are joined into one sequence.
A block attention mask sets which tokens each token can attend to.
A clean token attends to the clean tokens before it, as in ordinary causal attention.
A noisy token attends to the clean tokens of all earlier blocks and to itself and the noisy tokens before it in its own block, but not to the clean tokens of its own or later blocks, nor to other noisy blocks.
Each noisy block therefore predicts all of its tokens at once from the clean text before it, and these predictions are compared with the verifier's next-token distributions on the clean copy.
Because the mask keeps the blocks apart, one forward pass trains every block of a sequence.

This is not the case for a hybrid model.
A Gated DeltaNet (GDN) layer~\citep{yang2025gdn} does not keep the keys of earlier tokens, so there is nothing to mask.
Instead, it keeps a recurrent state
\begin{equation}
  S_t=\alpha_t S_{t-1}\bigl(I-\beta_t k_t k_t^{\top}\bigr)+\beta_t v_t k_t^{\top},\qquad o_t=S_t q_t,
  \label{eq:gdn}
\end{equation}
where $q_t$, $k_t$ and $v_t$ are the query, key and value vectors that the layer computes from token $t$, and $o_t$ is its output.
The state $S_t$ is a matrix that stores the tokens up to $t$ as associations from keys to values.
At each token, the gate $\alpha_t\in(0,1)$ decays the old state, and the write strength $\beta_t\in(0,1)$ sets how far the value stored under $k_t$ is replaced by $v_t$.
Each head of the layer has its own state, and the layer also passes its inputs through a short causal convolution before Eq.~\eqref{eq:gdn}.
Because $S_t$ folds every earlier token into one matrix, a mask cannot hide some of them. Each token sees only the state left by everything before it in the sequence.
If the noisy copy comes before the clean copy, the teacher reads noise.
If the clean copy comes first, the student reads its own future, and this information leak raises no error during training.

A brute-force solution runs a separate forward pass for every block, and each pass re-reads the whole prefix.
A per-block loop keeps a cache of the prefix, but it still runs one pass per block.
For a 4,096-token response with 16-token blocks, this means 256 forward passes instead of one.
To solve this problem, we trade memory for speed.
Our trainer processes each sequence in three stages:
\begin{enumerate}
  \item \textbf{Teacher pass.} One pass over the sequence with the adapters off. It keeps the attention KV cache, the convolution window at each block start, and the per-token GDN inputs $(k_t, v_t, \alpha_t, \beta_t)$.
  \item \textbf{Boundary states.} The GDN state at each block start is rebuilt from the saved inputs with Eq.~\eqref{eq:gdn} alone, without a forward pass through the model.
  \item \textbf{Student pass.} One forward pass over $G$ blocks. The attention layers keep \uno{}'s mask over the shared teacher KV cache, and the GDN layers start each block from its own rebuilt state.
\end{enumerate}
For the full-depth drafter, every response position is supervised, as in the original \uno{}.
On a 3.4K-token response with 16-token blocks, our trainer processes 800 positions per second on one H200, against 33 for a per-block loop and 9.6 for brute force, and it matches the per-block reference (Appendix~\ref{app:training}).

\paragraph{Loss.}
The original \uno{} defines a distillation term and a total variation (TV) term, weights every draft position equally, and trains its Qwen3-8B model with the TV term alone.
DFlash~\citep{chen2026dflash} instead gives a lower weight to positions further from the last known token.
We also use only the TV term, but follow DFlash's weighting, and minimize the position-weighted distance
\begin{equation}
  \mathcal{L}(\theta)=\sum_{s}\sum_{d=1}^{K} w_d\,\bigl\|q_\theta(\cdot\,|\,x_{<s},z_{s:s+d-1})-p(\cdot\,|\,x_{<s+d})\bigr\|_1,
  \label{eq:loss}
\end{equation}
where $s$ runs over block starts, $K$ is the block size, $z$ are the random placeholder tokens, $p$ is the verifier's next-token distribution, and $q_\theta$ is the drafter's. The $\ell_1$ distance is twice the TV distance.
The token $x_{s-1}$ before each block plays the role of the last committed token. Its row runs with the adapters off and predicts the first draft token exactly as the verifier does, so it needs no term. The $d$-th placeholder therefore predicts the $(d+1)$-th draft token. With $K=16$, training covers 17 draft tokens, and a round that drafts 16 tokens uses the first 15 placeholders.
The weights $w_d\propto e^{-(d-1)/\gamma}$ are normalized to average one over a block.
We also shift the block grid randomly at each visit, because a fixed grid teaches the drafter only one block alignment.
Section~\ref{sec:evaluation} gives the values of $K$ and $\gamma$.

\paragraph{Adapters.}
As in \uno{}, the drafter is the verifier with low-rank adapters (LoRA)~\citep{hu2022lora}. An adapted weight $W$ becomes $W+\tfrac{\alpha}{r}BA$ on the noisy rows, with rank $r$ and scale $\alpha/r$.
We add adapters to all 64 layers. They cover every projection of the attention layers and the MLPs, and the input and output projections of the GDN layers.
With rank 128 and scale 64, the adapters add 801M trainable parameters, about 3\% of the verifier.
Only the adapters are trained, so with the adapters off the model is exactly the verifier.
Truncating the trained adapters shows that the gain from extra rank shrinks as the rank approaches 128, so we keep rank 128 (Appendix~\ref{app:recipe}).

\subsection{Serving in vLLM}
\label{sec:serving}
We serve the verifier and the drafter in vLLM~\citep{kwon2023vllm}, because it is widely used in production, and we measure throughput there.
Each round runs the draft pass and the verify pass of Section~\ref{sec:uno-round}.

As in training, the GDN state causes problems.
After a rejection, the attention KV cache can simply be truncated, which is all that a dense model such as Qwen3-8B needs.
The GDN state cannot be rolled back in this way, because the rejected tokens are already folded into it.
This leads to two problems, and we change the serving path to solve each of them:
\begin{enumerate}
  \item \textbf{The draft pass would change the committed state.} The drafter reads the verifier's caches, so a draft pass that wrote its GDN updates there would fold the draft tokens into the state that the verifier reads next. Therefore, the drafter never writes committed state. It reads the verifier's committed KV cache and GDN state and writes its own GDN updates to a private scratch block. A bitwise check confirms that every committed state and KV slot is unchanged after the draft pass.
  \item \textbf{The verify pass would need a state per row.} The stock verification of vLLM stores the GDN state after every verified row, so that it can keep the state at the last accepted token. This needs one state page per row, 17 with 16-token blocks. Our verification is instead state-free. The verify kernel reads the committed GDN state and computes the output of every verified row without storing a state per row. After acceptance, a commit step advances the committed state over the accepted tokens only and restores the convolution window of each GDN layer. This follows TreeWY~\citep{ghantasala2026treewy}, which verifies GDN layers without a state snapshot per row and rebuilds only the accepted state. A request then needs two state pages instead of 17.
\end{enumerate}

\subsection{A Cheaper Drafter: Half Depth, Merged Adapters and Low Precision}
\label{sec:cheap-draft}
Section~\ref{sec:training} gives the recipe for a full-depth drafter, but its problem is clear.
To draft a few tokens, the drafter runs every layer of the verifier plus the adapters, which is 26.4B weight elements per pass, while the five-layer \dflash{} drafter reads 3.2B, including the verifier's output head.
Its round is therefore much longer, and it serves fewer tokens per second despite its higher $\tau$ (Section~\ref{sec:background}).

\paragraph{Half depth.}
One way to shorten the round is to run fewer layers in the drafter.
Qwen3.8-27B has 64 layers, arranged as 16 groups of three GDN layers followed by one attention layer.
With one request, the draft pass is limited by reading weights, so every skipped layer shortens it.
Skipping a layer only affects the new rows of each round. The drafter still reads the verifier's committed KV cache and GDN state at every layer it keeps, and the verifier computed that state at full depth.

The challenge is to pick which layers to skip.
Previous studies of layer pruning and self-speculative decoding show that the first and last layers should be kept and that many of the layers between them can be removed~\citep{gromov2025unreasonable,men2024shortgpt,zhong2024s3d}.
In sequential hybrid models such as Qwen3.5, drafting with whole layers is accepted far more often than drafting with one component type~\citep{borobia2026component}.
To test this on our model, we first serve an int4 copy of the full-depth drafter with some layers skipped, without retraining. With one request, each of its draft layers costs about 0.14\,ms on an H200.
This screen agrees with the earlier findings.
Skipping layers 0--7 drops the acceptance of the first drafted token to 0.21. Skipping six middle layers costs 1.7\% of $\tau$, ten cost 5.6\%, and sixteen cost more than half (Table~\ref{tab:skip}).
For short spans, skipping whole layers loses less $\tau$ per saved millisecond than skipping only their attention, GDN or MLP parts.
These losses are without retraining. With a trained linear map in place of the skipped layers and retrained adapters, the drafter can skip a much longer span.
Our best structure keeps layers 0--3 and 36--63, which is 32 of the 64 layers (24 GDN and 8 attention), and replaces layers 4--35 with a residual linear map, which we call the bridge,
\begin{equation}
  \hat h_{36}=h_4+h_4W+c,
  \label{eq:bridge}
\end{equation}
where $h_4$ is the hidden state entering layer 4, $\hat h_{36}$ is passed to layer 36, $W\in\mathbb{R}^{H\times H}$, $c\in\mathbb{R}^{H}$, and $H=5120$.
Similar to ReplaceMe~\citep{shopkhoev2025replaceme}, we initialize the bridge with a closed-form ridge fit on the verifier's hidden states.
This drafter reads about half of the full-depth draft weights per pass.
Appendix~\ref{app:depth} reports the other structures we tried.

Once the structure is fixed, we train it with the recipe of Section~\ref{sec:training}.
After a short stage that trains the bridge alone, we start from the full-depth adapters and train the adapters and the bridge together, which recovers more $\tau$ than training the bridge alone (Appendix~\ref{app:depth}).
On the 1,055 evaluation prompts, with both drafters in bf16, the half-depth drafter keeps 85\% of the full-depth $\tau$ with thinking on and off (Table~\ref{tab:anchor}).

\paragraph{Merged adapters.}
This drafter differs from the original \uno{} pair, in which the drafter and the verifier are the same model.
Once layers are skipped, the first row no longer reproduces the verifier's next token, so keeping the adapters off for it brings no benefit.
We therefore train every row, including the first, with the adapters on, which adds the first row to Eq.~\eqref{eq:loss} as a term with no placeholder, and then merge the adapters into the weights:
\begin{equation}
  W'=W+\tfrac{\alpha}{r}BA,
  \label{eq:merge}
\end{equation}
computed in FP32 from the bf16 weights of the verifier.
The result is a stand-alone drafter, like \dflash{}'s, with no adapter kernels and no switch between rows.
Its weights still come from the original model, and it still reads the verifier's committed caches and uses an fp8 copy of its output head.
On an H200, moving from the drafter with adapters to this retrained, merged drafter makes the system 1.7\%, 3.1\% and 3.0\% faster with 1, 8 and 32 requests.

\paragraph{Low-precision drafter.}
Finally, we store and run the drafter in low precision.
The verifier stays in bf16, so verification is unchanged.
We quantize the merged weights to int4 with GPTQ~\citep{frantar2023gptq}, estimating its Hessians from verifier passes on 128 held-out sequences of 1,024 tokens.
With up to 4 requests, a draft pass has at most 32 rows and is limited by reading weights, so int4, which reads about a quarter of the bf16 bytes, is the fastest.
With more requests, a pass has more than 32 rows, and an int4 matrix product becomes slower than an 8-bit one. The drafter therefore switches to an 8-bit copy of the same weights. Compared with int4 at every batch size, this switch makes the system 6\% faster with 8 requests and 12\% faster with 32 requests.
In int4, the weights of the drafter take 6.28\,GB, compared with 3.85\,GB for the bf16 \dflash{} drafter, and the 8-bit copy takes another 12.70\,GB. Table~\ref{tab:anchor} gives the memory that each drafter adds.
Including the output head, one draft pass with one request reads 7.6\,GB for our drafter and 6.4\,GB for \dflash{}, which reads the verifier's bf16 head.

\subsection{Speculation Budget by Batch Size}
\label{sec:budget}
The best number of drafted tokens depends on the batch size.
With one or two active requests, a verify pass is limited by reading weights, so extra rows cost almost nothing.
We draft 16 tokens and also verify the drafter's second choice at the first eight positions. We call these second choices sibling leaves. A leaf is accepted when the first choice is rejected and the leaf matches the verifier's top token. This tree is therefore exact for greedy decoding only. With sampling, we verify the 16 tokens as a chain.
As the batch grows, the verifier becomes compute-bound, and every extra row costs time while far positions are rarely accepted.
We therefore draft 7 tokens with 3--8 active requests, 6 with 9--16, and 4 with 17 or more.

We chose the table on 48 development prompts, which are not among the 192 timing prompts, and fixed it before the final comparison. \dflash{} uses its best number of drafted tokens at each concurrency, chosen on the same prompts.

\section{Experiments}
\label{sec:evaluation}
In this section, we compare our two \uno{} drafters with \dflash{}, the MTP head of the verifier and AR decoding, with 1 to 32 concurrent requests and with thinking on and off.
Specifically, we evaluate five systems:
\begin{enumerate}
    \item \textbf{\uno{}-Full}, the full-depth drafter of Section~\ref{sec:training}, which follows the original \uno{} recipe on Qwen3.8-27B and runs the verifier with its LoRA adapters, served in bf16;
    \item \textbf{\uno{}-Half}, our proposed drafter of Section~\ref{sec:cheap-draft}, which keeps half of the verifier's layers and has its adapters merged into the weights, served in int4 with up to 4 requests and in 8-bit with more;
    \item \textbf{\dflash{}}, the released drafter~\citep{inco2026dflash2}, as mirrored by Z~Lab~\citep{zlab2026qwen38dflash2}, served in bf16;
    \item \textbf{MTP head}, the MTP module that ships with the verifier~\citep{qwen2026qwen38}, a single layer that we apply once per drafted token; and
    \item \textbf{AR}, the verifier alone, decoding autoregressively.
\end{enumerate}

\subsection{Experimental Setup}
\label{sec:setup}
\paragraph{Hardware and software.}
We train both \uno{} drafters on H200 GPUs. \uno{}-Full is trained on eight H200s for 103 hours, which is 824 GPU-hours.
\uno{}-Half starts from \uno{}-Full and from a bridge that is pretrained alone for 240 updates. Its final joint stage takes 300 updates and 7.4 GPU-hours on two H200s, which is 0.9\% of the full-depth run.
Every result in this section is measured on a single H200 instance.\footnote{Results on a B200, where the drafter runs in NVFP4, are in Appendix~\ref{app:precision}.}
We serve all systems in vLLM 0.30.0~\citep{kwon2023vllm}, which we extend with the \uno{} draft round, the state-free verification and the commit step of Section~\ref{sec:serving}.
All systems use the same bf16 verifier and attention kernels. For verification, our drafters use our state-free kernel, and \dflash{} and the MTP head use the stock path of vLLM.

\paragraph{Training data.}
Our drafters are trained on the verifier's own responses to prompts from public datasets, which cover math, code, science, instruction following, chat, tool use and retrieval. Table~\ref{tab:data} in Appendix~\ref{app:settings} lists every source.
For \uno{}-Full, we train only the adapters, with one pass over 742,400 sequences. These sequences contain 2.0B tokens including the prompts, and 1.85B of them are supervised.
The final joint stage of \uno{}-Half uses 38,400 further sequences with 39.5M tokens. Their responses are the verifier's greedy outputs, of at most 1,024 tokens, to new prompts.
Both drafters use a block size of $K=16$ and the position weights of Eq.~\eqref{eq:loss} with $\gamma=7$.
We chose the prompt sources to cover the kinds of task in our evaluation, and we removed the evaluation prompts from the training data. The development prompts of our recipe experiments (Appendix~\ref{app:recipe}) form a separate set. We use \dflash{} as released, without further fine-tuning.

\paragraph{Evaluation data.}
We take 1,055 prompts from 22 public prompt sets, as collected in an evaluation suite of the Speculators library~\citep{redhat2025speculators}. These prompts fall into seven categories, namely math, code, science, chat, tool use, multilingual tasks and retrieval (Appendix~\ref{app:benchmarks}).
For the throughput, we use 192 of them, sampled in proportion to the seven categories, so that every concurrency that we test, from 1 to 32, divides them evenly. For the round cost, we use 48 of these 192 prompts. The 48 development prompts on which we chose the speculation budget (Section~\ref{sec:budget}) are not among the 192.
Each request generates at most 256 tokens and stops at the end-of-sequence (EOS) token. On the 1,055 prompts, 76\% of the AR outputs reach this limit with thinking on and 51\% with thinking off. On the 192 prompts, the shares are 74\% and 48\%.
We report the acceptance length and the throughput with thinking on and off.

\paragraph{Metrics.}
We focus on the following metrics:
\begin{enumerate}
  \item \textbf{Acceptance length} $\tau$ (Eq.~\eqref{eq:tau}), the number of tokens committed per round, including the first draft token (Section~\ref{sec:uno-round}).
  We measure it on all 1,055 prompts, with chains of 7 and 16 tokens for \uno{}, 7 for \dflash{} and 4 for the MTP head.
  \item \textbf{Round cost}, the time $c$ of one round (Eq.~\eqref{eq:cost}), split into the draft pass, the verify pass and the rest, which is mainly the commit step.
  We measure it with CUDA events in separate runs and turn the timers off when we measure throughput.
  \item \textbf{Throughput}, the number of generated tokens per second over the end-to-end wall time, including prefill.
  We keep $C$ requests active at a time, for $C=1,2,4,8,16,32$, and report the mean of four runs.
\end{enumerate}

We first report the acceptance length (Section~\ref{sec:acceptance}), then the throughput of each system as served (Section~\ref{sec:throughput}) and its round cost (Section~\ref{sec:roundcost}), and finally discuss what limits a self-drafter on a large model (Section~\ref{sec:eval-discussion}).

\subsection{Experimental Results}
\subsubsection{Acceptance Length}
\label{sec:acceptance}
\begin{table}[t]
  \caption{Acceptance length $\tau$ on the 1,055 prompts, with thinking on and off. $K$ is the number of drafted tokens, $d_1$ is the acceptance of the first draft token with thinking on, and GB is the GPU memory that each drafter adds to AR decoding, including its buffers. \uno{}-Full shares the weights of the verifier and adds only its adapters. \uno{}-Half has its own merged copy of its 32 layers, and the served drafter keeps this copy twice, in int4 and in 8-bit. A check mark shows the drafters served in Tables~\ref{tab:h200-throughput} and~\ref{tab:roundcost}.}
  \label{tab:anchor}
  \centering\small
  \setlength{\tabcolsep}{3.5pt}
  \begin{tabular}{@{}lcrrrrrr@{}}
    \toprule
    Drafter & Served & Layers & GB & $K$ & $d_1$ & On & Off \\
    \midrule
    \dflash{}, bf16 & \checkmark & 5 & 4.0 & 7 & 0.831 & 4.355 & 4.894 \\
    MTP head, bf16 & \checkmark & 1 & 1.0 & 4 & 0.815 & 3.328 & 3.818 \\
    \uno{}-Full, bf16 & \checkmark & 64 & 5.1 & 16 & 0.987 & 5.750 & 6.223 \\
     & & & & 7 & 0.989 & 4.912 & 5.196 \\
    \uno{}-Half, bf16 & & 32 & 28.4 & 16 & 0.857 & 4.903 & 5.298 \\
     & & & & 7 & 0.871 & 4.370 & 4.643 \\
    \uno{}-Half, int4 & \checkmark & 32 & 23.2 & 16 & 0.854 & 4.847 & 5.227 \\
     & & & & 7 & 0.864 & 4.331 & 4.602 \\
    \bottomrule
  \end{tabular}
\end{table}

Self-drafting gives the highest acceptance length.
Table~\ref{tab:anchor} shows the acceptance length of each drafter, with thinking on and off.
With 16 drafted tokens, \uno{}-Full commits 5.75 tokens per round with thinking on and 6.22 with thinking off, the most of all drafters. At the same block of 7 tokens, it still commits 13\% and 6\% more than \dflash{}. As Section~\ref{sec:uno-round} shows, this lead comes from the first draft token. The longer block of 16 tokens adds the rest of its lead.
The MTP head commits the fewest tokens, 3.33 and 3.82, because it drafts only 4 tokens.

\uno{}-Half, which we serve in int4, commits 4.85 and 5.23 tokens per round with 16 drafted tokens. This is 84\% of the acceptance length of \uno{}-Full in both modes.
Among the structures that we tried with about half of the draft weights, \uno{}-Half keeps the highest acceptance length, and skipping more layers lowers the acceptance length further (Appendix~\ref{app:depth}).
On the other hand, halving the depth gives up most of the first-token advantage, and \uno{}-Half gets the first draft token right in only 85.4\% of rounds.
With the same block of 7 tokens, it commits 4.33 and 4.60 tokens per round, on par with \dflash{} with thinking on and 6\% below it with thinking off.
Its higher acceptance length therefore comes from its longer block.
Running \uno{}-Half with int4 weights instead of bf16 lowers its acceptance length by about 1\%.

The \uno{} drafters commit the most tokens per round, but they are also much larger. \uno{}-Full runs 64 layers and \uno{}-Half 32, compared with 5 for \dflash{}. The authors of DFlash make a similar observation. In their study, an 8-layer drafter accepts 4--7\% more tokens per round than a 5-layer one, but it is no faster~\citep{chen2026dflash}.

\subsubsection{Throughput}
\label{sec:throughput}
\begin{table}[t]
  \providecommand{\pend}{\textcolor{placeholdergray}{\textit{pending}}}%
  \caption{Throughput in tokens/s of each system as served, on one H200, on the 192 prompts with at most 256 generated tokens and EOS honored. Our drafters use our state-free verification and, with one or two requests, sibling leaves. \dflash{} and the MTP head are served as released, with the stock verification of vLLM, and AR is the verifier alone. In parentheses is the number of drafted tokens $K$ at each load. Our drafters follow the speculation table of Section~\ref{sec:budget}, and \dflash{} uses its best $K$ at each load. Bold marks the highest throughput at each load.}
  \label{tab:h200-throughput}
  \centering\small
  \setlength{\tabcolsep}{4pt}
  \begin{tabular}{@{}lrrrrrr@{}}
    \toprule
    System & $C=1$ & 2 & 4 & 8 & 16 & 32 \\
    \midrule
    \multicolumn{7}{@{}l}{\textit{Thinking on}} \\
    \uno{}-Full (ours) & 159\,{\scriptsize(16)} & 294\,{\scriptsize(16)} & 468\,{\scriptsize(7)} & 796\,{\scriptsize(7)} & 1208\,{\scriptsize(6)} & 1682\,{\scriptsize(4)} \\
    \uno{}-Half (ours) & \textbf{236}\,{\scriptsize(16)} & \textbf{396}\,{\scriptsize(16)} & 638\,{\scriptsize(7)} & 1054\,{\scriptsize(7)} & 1522\,{\scriptsize(6)} & 2060\,{\scriptsize(4)} \\
    \dflash{} (released) & 215\,{\scriptsize(11)} & 395\,{\scriptsize(7)} & \textbf{683}\,{\scriptsize(7)} & \textbf{1066}\,{\scriptsize(7)} & \textbf{1536}\,{\scriptsize(6)} & \textbf{2155}\,{\scriptsize(4)} \\
    MTP head (released) & 163\,{\scriptsize(5)} & 310\,{\scriptsize(5)} & 547\,{\scriptsize(4)} & 903\,{\scriptsize(4)} & 1351\,{\scriptsize(3)} & 2058\,{\scriptsize(3)} \\
    AR & 65 & 124 & 233 & 416 & 738 & 1268 \\
    \midrule
    \multicolumn{7}{@{}l}{\textit{Thinking off}} \\
    \uno{}-Full (ours) & 169\,{\scriptsize(16)} & 312\,{\scriptsize(16)} & 488\,{\scriptsize(7)} & 801\,{\scriptsize(7)} & 1159\,{\scriptsize(6)} & 1594\,{\scriptsize(4)} \\
    \uno{}-Half (ours) & \textbf{249}\,{\scriptsize(16)} & 416\,{\scriptsize(16)} & 659\,{\scriptsize(7)} & 1057\,{\scriptsize(7)} & 1448\,{\scriptsize(6)} & 1955\,{\scriptsize(4)} \\
    \dflash{} (released) & 247\,{\scriptsize(11)} & \textbf{422}\,{\scriptsize(7)} & \textbf{715}\,{\scriptsize(7)} & \textbf{1099}\,{\scriptsize(7)} & \textbf{1523}\,{\scriptsize(6)} & \textbf{2052}\,{\scriptsize(4)} \\
    MTP head (released) & 186\,{\scriptsize(5)} & 352\,{\scriptsize(5)} & 594\,{\scriptsize(4)} & 962\,{\scriptsize(4)} & 1349\,{\scriptsize(3)} & 1998\,{\scriptsize(3)} \\
    AR & 65 & 123 & 228 & 401 & 649 & 1124 \\
    \bottomrule
  \end{tabular}
\end{table}

From Table~\ref{tab:h200-throughput}, we can see that, as served, \uno{}-Half is the fastest system with one request. With thinking on, it is 9.6\% faster than \dflash{} and 3.63 times as fast as AR decoding. With thinking off, it is 3.85 times as fast as AR decoding, but its lead over \dflash{} shrinks to 1.0\%, because \dflash{} with 11 drafted tokens then commits 5.58 tokens per round.
With two requests, \uno{}-Half is on par with \dflash{} with thinking on and 1.2\% slower with thinking off.

From 4 requests up, \uno{}-Half is no longer the fastest. With thinking on, it is on par with \dflash{} with 8 and 16 requests and 4--7\% slower with 4 and 32. With thinking off, it is 4--8\% slower. It still stays 1.62 times as fast as AR decoding with 32 requests.

These results compare the systems as served. With one or two requests, \uno{}-Half verifies a chain with sibling leaves using our state-free verification, while \dflash{} as released verifies a chain using the stock verification of vLLM.

We observe that the speed-up of \uno{}-Half over AR decoding starts higher than that of \dflash{}, at 3.63 times with one request compared with 3.31 times. Its speed-up falls faster with load, however, and \dflash{} overtakes it between 2 and 4 requests.
We attribute this to the speculation budget. As concurrency rises, every extra drafted token costs verify time, so from 4 requests up, \uno{}-Half and \dflash{} draft chains of the same length. With 32 requests, for example, both are fastest with only 4 drafted tokens.
The acceptance-length advantage of \uno{}-Half comes from its ability to commit more tokens with a long block, so it disappears with these short chains.
With 8 requests, both commit about the same number of tokens per round, 4.72 and 4.66 (Table~\ref{tab:roundcost}).
In this regime, the round cost decides the throughput, and it favors the much smaller drafter of \dflash{} (Section~\ref{sec:roundcost}).
We leave faster serving of \uno{}-style drafters at high concurrency for future work.

The other two systems show the two ends of the trade-off between the acceptance length and the cost of the draft pass.
\uno{}-Full commits the most tokens per round, but it is the slowest of the four drafters at every load.
With thinking on and off, it is 21--32\% slower than \dflash{}, because its draft pass runs all 64 layers of the verifier in bf16 (Section~\ref{sec:roundcost}).
Halving the depth therefore makes \uno{}-Half 1.5 times as fast as \uno{}-Full with one request.
The MTP head, in contrast, drafts with a single layer but commits the fewest tokens per round.
It is 24\% slower than \dflash{} with one request, but its gap narrows with load to about 4\% with 32 requests.
With 32 requests, it is as fast as \uno{}-Half with thinking on and faster with thinking off.

\subsubsection{Round Cost}
\label{sec:roundcost}
\begin{table}[t]
  \providecommand{\pend}{\textcolor{placeholdergray}{\textit{pending}}}%
  \caption{Round cost in ms of each system as served (Table~\ref{tab:h200-throughput}) with $C$ concurrent requests on one H200. Each value is the median over the steps in which all $C$ requests decode, from CUDA-event probes on 48 of the 192 prompts. ``Other'' is the commit, sampling and host work, and ms/tok divides the median round by $\tau$.}
  \label{tab:roundcost}
  \centering\small
  \setlength{\tabcolsep}{4pt}
  \begin{tabular}{@{}rlrrrrrr@{}}
    \toprule
    $C$ & System & $\tau$ & Draft & Verify & Other & Round & ms/tok \\
    \midrule
    1 & \uno{}-Full (ours) & 6.79 & 19.07 & 15.62 & 0.81 & 35.51 & 5.23 \\
     & \uno{}-Half (ours) & 5.95 & 4.27 & 15.90 & 0.82 & 21.00 & 3.53 \\
     & \dflash{} (released) & 5.21 & 1.99 & 17.44 & 0.69 & 20.12 & 3.86 \\
     & MTP head (released) & 3.92 & 4.40 & 15.31 & 0.67 & 20.38 & 5.20 \\
     & AR & 1.00 & --- & 14.42 & 0.66 & 15.08 & 15.08 \\
    \midrule
    8 & \uno{}-Full (ours) & 5.28 & 20.67 & 16.66 & 1.42 & 38.76 & 7.34 \\
     & \uno{}-Half (ours) & 4.72 & 6.23 & 16.95 & 1.41 & 24.59 & 5.21 \\
     & \dflash{} (released) & 4.66 & 2.14 & 19.13 & 0.71 & 21.99 & 4.72 \\
     & MTP head (released) & 3.66 & 3.60 & 17.20 & 0.70 & 21.50 & 5.88 \\
     & AR & 1.00 & --- & 15.81 & 0.67 & 16.49 & 16.49 \\
    \midrule
    32 & \uno{}-Full (ours) & 4.14 & 25.17 & 21.10 & 3.50 & 49.73 & 12.01 \\
     & \uno{}-Half (ours) & 3.83 & 8.95 & 21.83 & 3.48 & 34.25 & 8.95 \\
     & \dflash{} (released) & 3.78 & 2.61 & 27.34 & 0.84 & 30.81 & 8.15 \\
     & MTP head (released) & 3.21 & 2.86 & 23.66 & 0.75 & 27.28 & 8.51 \\
     & AR & 1.00 & --- & 18.06 & 0.72 & 18.78 & 18.78 \\
    \bottomrule
  \end{tabular}
\end{table}

To see why \uno{}-Half leads with one request but not with more, Table~\ref{tab:roundcost} splits the round time of each system into the draft pass, the verify pass and the rest, with 1, 8 and 32 concurrent requests.

With one request, a round of \uno{}-Half takes 21.0\,ms, close to the 20.1\,ms of \dflash{}, yet it commits 5.95 tokens per round compared with 5.21.
Its draft pass is longer, 4.3\,ms against 2.0\,ms. Its verify pass, on the other hand, is shorter, 15.9\,ms against 17.4\,ms, since our state-free verification costs less than the stock path of vLLM. This holds although it verifies 16 drafted tokens and 8 sibling leaves, while \dflash{} verifies 11 drafted tokens.
The two rounds therefore take about the same time, and with its higher acceptance length, \uno{}-Half spends less time per token, 3.53\,ms compared with 3.86\,ms.

As for \uno{}-Full, it commits the most tokens per round, 6.79, but its draft pass runs all 64 layers of the verifier in bf16 and takes 19.1\,ms, more than four times as long as that of \uno{}-Half.
Each of its tokens therefore costs 5.23\,ms, 1.5 times as much as with \uno{}-Half.
The MTP head has the opposite problem. Its round of 20.4\,ms takes about as long as that of \dflash{}, but it commits only 3.92 tokens per round, so each of its tokens costs 5.20\,ms.

With many requests, the draft pass costs more because the drafter is larger. \uno{}-Half runs 32 layers while \dflash{} runs 5, and it reads about four times as many weight elements per pass, 13.5B against 3.2B.
Its draft therefore takes 6.2\,ms with 8 requests and 9.0\,ms with 32, while that of \dflash{} stays below 2.7\,ms, and the ratio of the two draft times rises from 2.1 with one request to 2.9 and 3.4.
Since both drafters now commit about the same number of tokens per round, the acceptance length no longer covers this cost. By the estimate of Table~\ref{tab:roundcost}, \uno{}-Half spends about 10\% more time per token than \dflash{} with 8 and 32 requests. Table~\ref{tab:roundcost} counts only the steps in which all requests decode, so this gap is larger than the end-to-end gap of Table~\ref{tab:h200-throughput}.

A faster draft pass needs faster low-bit matrix products and cheaper reads of the committed state, and our profile in Section~\ref{sec:eval-discussion} shows which operations take the time.
With one request, the higher acceptance length of \uno{}-Half pays for its longer draft. With many requests and our current serving stack, the light 5-layer drafter of \dflash{} works better, which matches what we observe in Section~\ref{sec:throughput}.

\subsection{Discussion}
\label{sec:eval-discussion}

The main issue of self-drafting is the trade-off between the acceptance length and the round time of Eq.~\eqref{eq:cost}, and this trade-off becomes harder on a larger model.
Table~\ref{tab:draft-size} compares the size of the draft pass on the dense Qwen3-8B, where the original \uno{} was tested, and on Qwen3.8-27B.
On Qwen3-8B, the draft pass of \uno{} runs all 36 layers of the verifier with its adapters, which is 7.9B weight elements including the output head, while the five-layer DFlash drafter reads 1.7B.
On Qwen3.8-27B, the draft pass of \uno{}-Full grows with the verifier to 64 layers and 26.4B weight elements, while the drafter of \dflash{} keeps 5 layers and reads 3.2B.
The ratio between the two therefore grows from 4.7 to 8.3.
Halving the depth brings \uno{}-Half back to a ratio of 4.2, which is close to that of the original setting, but it pays for this with the first-token advantage.
With short blocks, it commits about as many tokens per round as \dflash{}, while its draft pass takes 2.9 times as long with 8 requests and 3.4 times with 32.
In addition, the number of layers matters as well as the number of weights, as we discuss next.
\begin{table}[t]
  \caption{Size of the draft pass on the dense Qwen3-8B, where the original \uno{} was tested, and on Qwen3.8-27B. Sizes are the weight elements read per draft pass, including the output head of the verifier, which the DFlash drafters share. For Qwen3-8B, we compute them from its model card (6.95B non-embedding parameters and a 0.62B output head), the 0.35B adapters of \uno{}~\citep{sahoo2026uno} and the 1.05B DFlash drafter~\citep{sahoo2026uno,chen2026dflash}. The ratio divides the size of the self-drafter by that of the DFlash drafter.}
  \label{tab:draft-size}
  \centering\small
  \setlength{\tabcolsep}{5pt}
  \begin{tabular}{@{}lrlrrlrrr@{}}
    \toprule
    & & \multicolumn{3}{c}{Self-drafter} & \multicolumn{3}{c}{DFlash drafter} & \\
    \cmidrule(lr){3-5}\cmidrule(lr){6-8}
    Verifier & Layers & Drafter & Layers & Size & Drafter & Layers & Size & Ratio \\
    \midrule
    Qwen3-8B, dense & 36 & \uno{} & 36 & 7.9B & DFlash & 5 & 1.7B & 4.7 \\
    Qwen3.8-27B, hybrid & 64 & \uno{}-Full & 64 & 26.4B & \dflash{} & 5 & 3.2B & 8.3 \\
     & & \uno{}-Half & 32 & 13.5B & \dflash{} & 5 & 3.2B & 4.2 \\
    \bottomrule
  \end{tabular}
\end{table}

Table~\ref{tab:draft-profile-main} shows where the time of the draft pass goes, and that every layer adds a cost beyond reading its weights.
With one request, the operations other than the matrix products, such as the GDN and convolution layers, the attention over the committed cache and the norms, take 1.1\,ms of the 4.3\,ms draft pass of \uno{}-Half.
This part grows to 2.9\,ms with 32 requests, while the same part of the 5 layers of \dflash{} takes only 0.32 to 0.64\,ms.
Moreover, the small matrix products of each layer stream at only 2.2\,TB/s in int4, which is about half of the peak bandwidth of the H200.
With one request, the matrix products of \uno{}-Half therefore take 3.15\,ms against 1.66\,ms for \dflash{}, although they read only 1.2 times as many bytes, 7.6\,GB compared with 6.4\,GB.
\begin{table}[t]
  \caption{Where the time of the draft pass goes, in ms per pass on one H200, profiled with Nsight Systems on the 48 development prompts. Other operations include the idle gaps between kernels.}
  \label{tab:draft-profile-main}
  \centering\small
  \setlength{\tabcolsep}{5pt}
  \begin{tabular}{@{}lrrrrrr@{}}
    \toprule
    & \multicolumn{3}{c}{\uno{}-Half, 32 layers} & \multicolumn{3}{c}{\dflash{}, 5 layers} \\
    \cmidrule(lr){2-4}\cmidrule(l){5-7}
    ms per draft pass & $C=1$ & 8 & 32 & $C=1$ & 8 & 32 \\
    \midrule
    Matrix products and output head & 3.15 & 4.73 & 6.01 & 1.66 & 1.75 & 1.99 \\
    Other operations & 1.12 & 1.45 & 2.86 & 0.32 & 0.38 & 0.64 \\
    Whole draft pass & 4.27 & 6.18 & 8.87 & 1.98 & 2.13 & 2.63 \\
    \bottomrule
  \end{tabular}
\end{table}

The architecture of a separate drafter such as \dflash{} can be chosen freely, and the DFlash drafters keep 5 layers for verifiers of 4B, 8B and 27B parameters~\citep{chen2026dflash,zlab2026qwen38dflash2}.
A self-drafter, in contrast, inherits the layer structure of its verifier, including its depth, its hidden size and its GDN layers, so its draft cost grows with the verifier.

On the other hand, the advantage of self-drafting is that it is built on the verifier itself. 
With only its adapters trained, in one pass over 2.0B tokens and 824 H200 GPU-hours, \uno{}-Full reaches the highest acceptance length of all drafters (Section~\ref{sec:acceptance}).
For comparison, the original \uno{} trains its Qwen3-8B adapters for three epochs on 14.7B tokens~\citep{sahoo2026uno}, and the published DFlash recipe trains for six epochs on about 800K samples~\citep{chen2026dflash}.
The training data and compute of \dflash{} are not reported.
\uno{}-Half starts from \uno{}-Full and adds 540 updates, 240 for the bridge alone and 300 for the joint stage.
Moreover, while its learning rate was constant, the acceptance length of \uno{}-Full rose by about 0.14 per doubling of the training tokens (Appendix~\ref{app:recipe}).
This suggests that on a large model, the cost of the draft pass limits a self-drafter more than its acceptance length does.

\section{Conclusion}
\label{sec:conclusion}
We study how a LoRA-based self-drafter performs on Qwen3.8-27B, a large hybrid model.
With thinking on, our full-depth drafter, \uno{}-Full, commits 13\% more tokens per round than \dflash{} at the same block size. 
With thinking on and off, it has the highest acceptance length of all the drafters that we test on our 1,055 evaluation prompts.
Moreover, we train only its adapters, with one pass over 2.0B tokens, fewer tokens than the original \uno{} uses for Qwen3-8B.

We also propose \uno{}-Half, which reduces the size of the drafter by replacing 32 of its 64 layers with a learned linear map.
It keeps 84\% of the acceptance length as served, and with one request it needs less than a quarter of the draft time of the full-depth drafter.
On one H200 with one request and thinking on, it achieves 9.6\% higher throughput than \dflash{} as released and 3.6 times that of AR decoding.

From 4 requests up, \uno{}-Half is no longer faster than \dflash{} as released.
To understand why, we compare the size of the two drafters and profile the draft pass. We find two causes for the extra draft time. 
Firstly, the drafter of \uno{}-Half reads about four times as many weights per pass as that of \dflash{}, 13.5B against 3.2B.
Secondly, it runs 32 layers against 5, and every layer adds a cost beyond reading its weights.
With one request, the higher acceptance length pays for this cost, but this advantage disappears as the number of requests grows.
This cost grows with the verifier, because a self-drafter inherits the hidden size, the layers and the layer types of its verifier.
Therefore, acceptance length alone is not the right target for self-drafting on a large model.
Future work can reduce the cost of the draft pass with faster low-bit matrix products and cheaper reads of the committed state.

\FloatBarrier
\bibliographystyle{icml2026}
\bibliography{references}

\clearpage
\appendix

\section{Training Details}
\label{app:training}
In this appendix, we describe the checks behind the trainer of Section~\ref{sec:training}, the settings and data of both drafters, and how the training recipe developed.

\subsection{Trainer Checks}
\label{app:trainer-check}
We check that our trainer computes what a per-block implementation computes.
The ground truth is brute force on an fp32 copy of the model. For each block, the sequence up to that block is rebuilt and run without any cache.
We compare our trainer with four reference paths: a per-block reference implementation of \uno{} for hybrid models, which we run twice, its one-shot prefill variant, a token-by-token variant, and brute force in bf16.
All paths use the same noise and the same adapter values.
In bf16, every path differs from the truth by almost the same amount, so a tolerance taken from the run-to-run noise of one path rejects correct code by chance.
Instead, a candidate passes if its error against the truth exceeds the worst reference error by at most the spread between the reference paths themselves.
We apply this rule to the probability-$\ell_1$ distance of the student and of the verifier distributions (mean and 99th percentile), to the 99th percentile of the largest logit difference, and to the relative $\ell_2$ error of the gradient.
To check that the rule can fail, every run also includes a leaky variant in which each block sees future tokens.

Table~\ref{tab:trainer-check} shows the student distance.
Our trainer passes in every run on both models, and the leaky variant is rejected in every run, by a factor of 3 to 4.5 on the mean distance.
In addition, three identities hold bit for bit.
Firstly, with one block per student pass, our trainer reproduces the per-block forward pass of the reference in logits and gradients.
Secondly, the GDN states rebuilt from the saved inputs equal the states stored during the teacher pass.
Thirdly, with the adapters off, the hidden states, 16 greedy tokens and their logits equal those of the original model, before and after three optimizer updates.
During the training of \uno{}-Full, the model with the adapters off stayed bitwise equal to the original model at all 1,450 checkpoints.
\begin{table}[htbp]
\caption{Equivalence check of the trainer. Each value is the mean probability-$\ell_1$ distance between the student's draft distributions and the fp32 brute-force truth, pooled over the rows of one run. The reference paths are the per-block reference implementation (run twice), its one-shot prefill variant, a token-by-token variant and brute force in bf16. The candidates are our trainer with 1, 4 and all blocks per student pass, from rebuilt and from stored GDN states. A candidate passes if it stays below the bound, which is the worst reference error plus the spread between the references. The leaky variant lets each block see future tokens.}
\label{tab:trainer-check}
\centering\small
\begin{tabular}{@{}lcccc@{}}
\toprule
Model and run & References & Our trainer & Bound & Leaky variant \\
\midrule
Qwen3.5-0.8B, $K=8$, three 512-token responses & 0.0273--0.0276 & 0.0271--0.0274 & 0.0280 & 0.0922 \\
Qwen3.5-0.8B, $K=16$ & 0.0275--0.0279 & 0.0274--0.0275 & 0.0282 & 0.0833 \\
Qwen3.5-0.8B, $K=16$, block grid from the sequence start & 0.0266--0.0277 & 0.0270--0.0271 & 0.0287 & 0.0848 \\
Qwen3.8-27B, $K=16$, three 3.4K--4K-token sequences & 0.0204--0.0207 & 0.0207--0.0209 & 0.0210 & 0.0935 \\
\bottomrule
\end{tabular}
\end{table}

The trainer is also much faster.
On one 3.4K-token response with 16-token blocks, brute force runs 215 forward passes and trains 9.62 response positions per second on one H200.
The reference loop runs two passes per block, one that extends the clean cache and one over the noisy block, 429 in all, and trains 33.45 positions per second. Brute force runs fewer passes, but each rebuilds the whole prefix.
Our trainer, with 32 blocks per student pass, runs 8 passes, one teacher pass and seven student passes, and trains 799.7 positions per second. This comparison uses 32 blocks per pass. With the 64 that we use for training, the trainer is faster still.
Its memory grows with the number of blocks per pass.
About 70\,GB is fixed. It holds the weights, the adapters with their gradients and optimizer moments, and the saved GDN inputs.
Each rebuilt state adds 0.151\,GB, and each student token about 23\,MB.
With 16-token blocks, up to 96 blocks fit on one H200, and the throughput is highest with 64, which we use for both drafters.

\subsection{Settings and Data}
\label{app:settings}
Table~\ref{tab:hparams} lists the training settings of both drafters.
\uno{}-Half starts from \uno{}-Full. It keeps \uno{}-Full's adapters and optimizer moments for the 32 kept layers, and its bridge starts from the bridge-only drafter of Table~\ref{tab:depth} (Appendix~\ref{app:depth}).
Its first draft row is trained with the adapters on and with its own loss weight, because after the merge this row no longer reproduces the verifier (Section~\ref{sec:cheap-draft}).
\begin{table}[htbp]
\caption{Training settings of the two drafters. Both are trained with the loss of Eq.~\eqref{eq:loss}, random block phase and AdamW, on H200 GPUs. Tokens include the prompts, and supervised tokens are the response positions that enter the loss.}
\label{tab:hparams}
\centering\small
\begin{tabularx}{\linewidth}{@{}lYY@{}}
\toprule
Setting & \uno{}-Full & \uno{}-Half \\
\midrule
Start & new adapters ($B=0$) on all 64 layers & \uno{}-Full's final adapters and optimizer moments, for the 32 kept layers; the bridge from the 240-update bridge-only stage (Table~\ref{tab:depth}) \\
Adapters & rank 128, $\alpha=8192$ ($\alpha/r=64$), 801M parameters & as \uno{}-Full; the bridge adds $W\in\mathbb{R}^{5120\times5120}$ and $c$ \\
First draft row & adapters off, as in \uno{} & adapters on, with loss weight 2.735 \\
Block size, blocks per student pass & $K=16$, $G=64$ & $K=16$, $G=64$ \\
Position weights & $e^{-(d-1)/7}$ with mean 1, from 2.3711 at $d=1$ to 0.2782 at $d=16$ & as \uno{}-Full \\
Optimizer & AdamW, $\beta=(0.9,0.999)$, no weight decay, gradient clipping at 1.0 & as \uno{}-Full; the bridge matrix and bias form separate parameter groups, each with a peak learning rate of $10^{-3}$ times the RMS of its initial values ($7.54\times10^{-5}$ and $5.93\times10^{-4}$), on the adapters' schedule \\
Learning rate & $10^{-5}$; 116 warmup updates, linear decay over the last 1,160 & $10^{-5}$; 15 warmup updates, linear decay over the last 284 \\
Updates $\times$ sequences & $5{,}800\times128$ & $300\times128$ \\
Data & 742,400 sequences, each seen once; at most 4,095 tokens & 38,400 new sequences, each seen once; responses of at most 1,024 tokens \\
Tokens (supervised) & 2.01B (1.85B) & 39.5M (27.5M) \\
Compute & 8 H200s for 103 hours (about 824 GPU-hours) & 2 H200s, 7.4 GPU-hours \\
\bottomrule
\end{tabularx}
\end{table}

Table~\ref{tab:data} lists where the prompts come from.
For both drafters, the verifier writes every response itself with thinking on, in its own chat template, as at serving time.
\uno{}-Full's data are six slices with fixed shares, each aimed at a task type of our earlier development benchmarks, and each sequence has at most 4,095 tokens.
\uno{}-Half's data are 38,400 new prompts.
Half of them are a mix of the request types that a deployed model serves, such as chat, function calling, software engineering, translation, summarization and retrieval, and the other half come from the same task types as \uno{}-Full's.
We chose these sources to cover the kinds of task in our evaluation, so our drafters are trained for its domains, although no evaluation prompt appears in the training data. The model card of \dflash{} does not describe its training data.

We remove every training prompt that overlaps the evaluation.
For \uno{}-Full, a prompt is dropped if its text equals a prompt of the suite, shares a 13-word span with one, or contains a suite prompt that is too short for the span rule. Spans that appear in five or more suite prompts are ignored as boilerplate.
The reference is all 6,448 prompts of the suite files that our 1,055 prompts are drawn from, not only the sampled ones.
The same span rule also removes overlaps with our earlier development prompts and with the full test sets of their six benchmarks.
In addition, 240 held-out sequences, which we later use to calibrate the quantization, are kept out of training.
For \uno{}-Half, the check uses 16-token windows, normalized text and containment against the same suite and our other prompt sets.
It finds no overlap in the whole 256,000-prompt pool from which \uno{}-Half's prompts are taken, and it catches all 200 overlaps that we planted to test it.
\begin{table}[htbp]
\caption{Prompt sources of the training data. Every response is written by the verifier itself with thinking on, sampled with temperature 0.6, top-$p$ 0.95 and top-$k$ 20 for \uno{}-Full and greedily for \uno{}-Half. \uno{}-Full's data are six slices with fixed shares. When a source ran out, the slice was topped up from the sources listed after it. \uno{}-Half's data are new prompts, half of them a mix of the request types served in practice and half from the same task types as \uno{}-Full's.}
\label{tab:data}
\centering\small
\begin{tabularx}{\linewidth}{@{}llYr@{}}
\toprule
Drafter & Slice & Prompt sources & Share or rows \\
\midrule
\uno{}-Full & math & OpenThoughts3 math; OpenMathInstruct-2 & 35\% \\
 & science & OpenThoughts3 science; OpenScienceReasoning-2 & 10\% \\
 & code & OpenThoughts3 code; OpenCodeReasoning; rStar-Coder & 25\% \\
 & Python code & evol-codealpaca; OpenCodeInstruct & 10\% \\
 & instruction following & AutoIF; IF\_multi\_constraints; RLVR-IFeval & 15\% \\
 & instruction following & Tulu~3 personas & 5\% \\
\midrule
\uno{}-Half & chat and instructions & UltraChat, UltraFeedback, LMSYS and AutoIF prompts (via Open-PerfectBlend); OASST2; SmolTalk constraints; Dolly writing & 4,372 \\
 & question answering & NQ-Open; Dolly QA and context QA & 2,035 \\
 & function calling & Glaive; APIGen & 3,490 \\
 & software engineering & SWE-rebench; SWE-Gym; SWE-smith & 1,746 \\
 & multilingual & Aya; translation of CNN/DailyMail articles & 2,611 \\
 & summarization & CNN/DailyMail; Dolly summarization; BillSum & 1,745 \\
 & retrieval & RAG-12000; Glaive RAG & 3,201 \\
 & math, science, code & OpenMathInstruct-2 (8,400); OpenScienceReasoning-2 (2,400); rStar-Coder (6,000); OpenCodeInstruct (2,400) & 19,200 \\
\bottomrule
\end{tabularx}
\end{table}

\subsection{How the Recipe Developed}
\label{app:recipe}
Table~\ref{tab:training} shows how the recipe of \uno{}-Full developed.
Arm~1 follows the original \uno{} recipe on responses written by another model.
Arm~2 trains on the verifier's own responses to the same prompts and changes five other settings at the same time, so its mean paired gain of 0.65 tokens per round over arm~1 cannot be assigned to any single change.
Arms 2.1 and 2.2 continue arm~2 on new data and differ only in the training block size.
Served with 16-token blocks, training with 16-token blocks instead of 8 gave no clear benefit. Over 48 prompts, the mean paired change in $\tau$ is $-0.146$ tokens per round (standard error 0.130), with 23 prompts up and 24 down (sign test $p=1.0$).
\uno{}-Full then trains new adapters with 16-token blocks on 2.01B tokens.
While its learning rate was constant, its acceptance length with thinking on, measured as in the last row of Table~\ref{tab:training}, rose by about 0.14 per doubling of the training tokens, from 5.14 at 346M tokens to 5.37 at 1.04B. After the learning rate decayed, the final drafter reached 5.55 at 2.01B tokens.
\begin{table}[htbp]
\caption{How the training recipe of \uno{}-Full developed. Each drafter is a full-depth adapter on the same verifier. Tokens are the training tokens seen. The first four rows are measured with our trainer's own greedy speculative decoder on 48 prompts from six benchmarks, with thinking on, 256 generated tokens and the block size $K$ given. The last row is measured in vLLM on the 1,055 prompts of Appendix~\ref{app:benchmarks} with EOS ignored, as in Table~\ref{tab:suite}, with thinking on and off. Arms 1 and 2 differ in six ways at once, so their gap is not due to the response source alone. Arms 2.1 and 2.2 are matched and differ only in the training block size.}
\label{tab:training}
\centering\small
\begin{tabularx}{\linewidth}{@{}lYrcc@{}}
\toprule
Drafter & Change & Tokens & Eval $K$ & $\tau$ \\
\midrule
Arm 1 & \uno{}'s recipe on OpenThoughts3 responses written by another model & 312M & 8 & 4.07 \\
Arm 2 & the verifier's own responses, its chat template, $\alpha/r=64$, position weights, random block phase, learning-rate decay & 304M & 8 & 4.69 \\
Arm 2.1 & arm 2 continued on 232M new tokens, trained with $K=8$ & 535M & 16 & 5.438 \\
Arm 2.2 & as arm 2.1, trained with $K=16$ & 535M & 16 & 5.340 \\
\uno{}-Full & new adapters, $K=16$, 5,800 updates & 2.01B & 16 & 5.549 / 5.662 \\
\bottomrule
\end{tabularx}
\end{table}

Two further results shaped the recipe.
Firstly, the block grid has to move.
In an overfit test on 9 prompts, a drafter trained on a fixed grid predicted 92.5\% of the future tokens where training had placed the block starts, but only 15--27\% one to eight positions away, and real decoding leaves the grid after its first partial acceptance.
Shifting the grid randomly at each visit costs nothing and raised $\tau$ on the training text from 4.43 to 6.27, and on held-out text from 3.09 to 3.39.
Secondly, the TV loss stops learning at high learning rates.
On Qwen3.5-0.8B, with learning rates of $10^{-4}$ and above, the gradient norm fell to between $10^{-10}$ and $10^{-8}$ and the loss rose to about 2, its largest value, so both drafters use $10^{-5}$.

Finally, we did not train adapters of a higher rank, but we checked whether rank 128 limits \uno{}-Full.
We kept only the top $k$ singular directions of each trained adapter and measured $\tau$ in vLLM on 745 development prompts, with one request, thinking on, greedy decoding, 256 generated tokens and an int4 copy of the drafter with round-to-nearest rounding.
With all 128 directions, $\tau$ is 5.377.
Keeping 96 directions lowers it by 0.024 (standard error 0.008), and keeping 64 lowers it by 0.097 (standard error 0.010). On 265 of these prompts, keeping 16 lowers it by 0.65.
The gain per doubling of rank is therefore 0.126 from rank 64 to 96, but only 0.057 from 96 to 128.
If training at a rank does at least as well as truncating to it, and if the gain per doubling does not grow above rank 128, rank 256 would raise $\tau$ by at most about 0.06 (95\% interval 0.02 to 0.10).
This gain is of the same size as in the original \uno{}, where rank 256 raised the mean number of tokens per forward pass of a Qwen3-8B drafter from 2.39 to 2.47, at a higher inference cost~\citep{sahoo2026uno}.
For \uno{}-Full, it would not pay.
From measured kernel times, unmerged rank-256 adapters would add 0.46 to 0.87\,ms to a round of 26.2\,ms in an earlier build, so they would need a gain of 0.09 to 0.18.
\uno{}-Half merges its adapters, so its rank costs nothing at serving, but a higher rank would mean training \uno{}-Full again.
Both assumptions are untested, and a higher rank trained on more data might still use directions that rank 128 does not need.

\section{Correctness Checks}
\label{app:correctness}
Verification is greedy decoding against the unchanged bf16 verifier, but the serving path of Section~\ref{sec:serving} is new code.
We therefore check it in three ways, all on the 48 development prompts with thinking on and EOS ignored: whether a draft pass ever changes the committed state, how closely the state-free verification matches the stock verification of vLLM, and how often the output differs from AR decoding.

\paragraph{State isolation.}
After every draft pass, we compare every committed attention KV slot and every GDN convolution and recurrent state block with a copy taken before the pass, bit for bit.
This is 112 tensors per round, and any change stops the run.
The check passed over 1,200 rounds with one request, 800 rounds with 8 requests, where the W8A8 copy drafts, and 600 rounds with 32 requests.

\paragraph{State-free verification.}
This check concerns the verify pass, not the draft pass.
Our state-free verification computes the GDN outputs and the committed state of the stock verification, but it reorders an fp32 reduction, so the two are numerically equivalent rather than bitwise equal.
To measure the difference, we let the stock verification serve while the state-free kernel runs on the same inputs into scratch memory, and we compare every element of the committed state and of the GDN output, in eager mode with 128 generated tokens.
In the appendix, \dflash{}-SF and MTP-SF denote \dflash{} and the MTP head served with our state-free verification. They are not part of the main comparison.
We run the check with \dflash{}-SF, which uses the same kernel as \uno{}-Half, and with the native one-layer multi-token prediction (MTP) head of Qwen3.8-27B verified the same way.
Table~\ref{tab:sf-check} shows that 90\% to 92\% of the state elements are exactly equal and at least 99.7\% are within 16 units in the last place.
The largest absolute difference is $7.6\times10^{-6}$, and no committed page differs by more than $6.2\times10^{-8}$ in relative $\ell_2$ norm, whereas a wrong or leaked page would differ by order one.
The check does not compare logits.
\begin{table}[htbp]
\caption{State-free verification against the stock verification of vLLM, on one H200, on the 48 development prompts with 128 generated tokens in eager mode. The stock verification serves, and the state-free kernel runs on the same inputs into scratch memory. Exact, $\le1$ and $\le16$ ulp are shares of all committed-state elements compared. The relative $\ell_2$ difference is the largest over committed state pages. The last column counts the GDN output elements that differ, with their share in brackets.}
\label{tab:sf-check}
\centering\small
\setlength{\tabcolsep}{4pt}
\begin{tabular}{@{}lrrrrrrrr@{}}
\toprule
Run & Rounds & Elements & Exact & $\le1$ ulp & $\le16$ ulp & Max abs & Max rel.\ $\ell_2$ & GDN outputs differing \\
\midrule
\dflash{}-SF, $C=1$ & 1,341 & 50.6G & 89.71\% & 96.21\% & 99.74\% & $5.7\times10^{-6}$ & $6.0\times10^{-8}$ & 46,636 ($1.5\times10^{-5}$) \\
\dflash{}-SF, $C=8$ & 281 & 58.5G & 89.92\% & 96.30\% & 99.75\% & $7.6\times10^{-6}$ & $6.2\times10^{-8}$ & 53,731 ($1.5\times10^{-5}$) \\
MTP-SF, $C=1$ & 2,051 & 77.4G & 92.21\% & 97.30\% & 99.81\% & $3.8\times10^{-6}$ & $5.6\times10^{-8}$ & 24,554 ($1.0\times10^{-5}$) \\
MTP-SF, $C=8$ & 361 & 87.4G & 92.28\% & 97.33\% & 99.82\% & $3.8\times10^{-6}$ & $6.2\times10^{-8}$ & 27,316 ($1.0\times10^{-5}$) \\
\bottomrule
\end{tabular}
\end{table}

\paragraph{First divergence from AR decoding.}
We decode the same prompts with AR decoding and one request, keep the verifier's two most likely tokens at every position, and find the first position at which another run differs from it.
Table~\ref{tab:divergence} shows the result.
AR decoding itself is not bitwise repeatable on this stack. A second AR run with one request produces the same 256 tokens on only 16 of the 48 prompts.
\uno{}-Half matches the reference about as often, on 15 prompts with one request and on 17 with 8 requests, and \dflash{}-SF on 12.
Every observed first difference, in every run, occurred where the reference's two most likely tokens were within 0.5 nats of each other.
In 98 of the 100 divergences of the speculative runs, the divergent token is the verifier's second choice.
Both systems verify greedily against the same bf16 model, and on these 48 prompts they differ from AR decoding about as often as AR decoding differs from itself, and only at near-ties.
The same holds for the MTP head with state-free verification. It reproduces AR decoding on 18, 16 and 12 of the 48 prompts with 1, 2 and 4 requests, and no divergence before the first EOS exceeds 0.25\,nats.
\begin{table}[htbp]
\caption{First divergence from AR decoding on the 48 development prompts (one H200, thinking on, 256 generated tokens with EOS ignored, greedy). The reference is one AR run with one request. A row is identical when all 256 tokens match the reference. The margin is the reference's log-probability gap between its top two tokens at the first divergent position, and the last column counts the divergences where the other run picked the reference's second choice.}
\label{tab:divergence}
\centering\small
\begin{tabular}{@{}lrrrrr@{}}
\toprule
Run & Identical & Diverged & Median first divergence & Largest margin (nats) & Second choice \\
\midrule
AR, one request, second run & 16 & 32 & 107 & 0.500 & 32 / 32 \\
AR, 8 requests & 18 & 30 & 128 & 0.500 & 30 / 30 \\
\uno{}-Half, one request & 15 & 33 & 127 & 0.125 & 33 / 33 \\
\uno{}-Half, 8 requests & 17 & 31 & 150 & 0.500 & 29 / 31 \\
\dflash{}-SF, one request & 12 & 36 & 133 & 0.500 & 36 / 36 \\
\bottomrule
\end{tabular}
\end{table}

\paragraph{Scope.}
All checks use greedy decoding.
With one or two requests, the sibling leaves of Section~\ref{sec:budget} are accepted when they equal the verifier's most likely token, so the tree keeps the verifier's output only under greedy decoding. With sampling, the leaves would need a rejection rule.
In one screening run each with sampling (temperature 1.0, top-$p$ 0.95, top-$k$ 20) and one request, \uno{}-Half as a 16-token chain, whose greedy drafts pass through the rejection sampler of vLLM, commits 3.77 and 4.58 tokens per round with thinking on and off, against 3.57 and 4.44 for \dflash{} with 7 drafted tokens, and it is 6.5\% slower in both modes.

\subsection{Answer Quality}
\label{app:quality}
Both speculative systems verify greedily against the same bf16 model as AR decoding, so their answers can differ only where numerical differences change the output.
As a numerical check, we score the answers to the 150 GSM8K, MATH-500 and HumanEval prompts of our suite, decoded greedily with 32 concurrent requests, EOS honored and at most 7,168 generated tokens with thinking on and 4,096 with thinking off.
We match each prompt to its reference answer on Hugging Face by its text, which finds all 150.
We grade the answer text that the model returns after its thinking.
For GSM8K, we compare the last \texttt{\textbackslash boxed\{\}}, or else the last number, with the reference numerically. For MATH-500, we compare the last \texttt{\textbackslash boxed\{\}} with the reference after a light normalization, or by numerical value. For HumanEval, we run the last Python block with the task's tests in a sandbox without network access.
With thinking on, an output without the end-of-thinking marker has no answer and counts as wrong.
We report cap hits separately.
We leave out GPQA, whose reference answers are gated.
Table~\ref{tab:quality} gives the scores.
With thinking on, the two AR runs answer 47 and 47 GSM8K, 42 and 42 MATH-500 and 44 and 45 HumanEval prompts correctly, \uno{}-Half 47, 43 and 43, and \dflash{}-SF 47, 40 and 44.
With thinking off, AR answers 48 and 47, 40 and 43, and 50 and 50, \uno{}-Half 49, 42 and 50, and \dflash{}-SF 47, 42 and 49.
Every score of \uno{}-Half and \dflash{}-SF is within 2 answers of both AR runs, while the two AR runs themselves differ by up to 3.
The whole outputs fork from the first AR run at a similar rate for every system. With thinking on, the second AR run, \uno{}-Half and \dflash{}-SF reproduce it on 54, 49 and 46 of the 150 prompts.
These runs did not record the verifier's margins. The evidence that forks happen at near-ties comes from the development prompts (Table~\ref{tab:divergence}).
This check is small and does not prove that the output is unchanged. We did not score \uno{}-Full.
\begin{table}[htbp]
\caption{Answer quality on the 150 GSM8K, MATH-500 and HumanEval prompts of the suite, as correct answers out of 50 per benchmark, with 32 concurrent requests on one H200. Decoding is greedy with EOS honored, with at most 7,168 generated tokens with thinking on and 4,096 with thinking off. We grade the answer text that the model returns. With thinking on, an output without the end-of-thinking marker counts as wrong. Cap hits, out of 150, are reported separately. \dflash{}-SF drafts 4 tokens, as does \uno{}-Half with 32 requests. AR decoding ran twice to show its own spread. \uno{}-Full was not scored.}
\label{tab:quality}
\centering\small
\begin{tabular}{@{}lcccccccc@{}}
\toprule
& \multicolumn{4}{c}{Thinking on} & \multicolumn{4}{c}{Thinking off} \\
\cmidrule(lr){2-5}\cmidrule(l){6-9}
System & GSM8K & MATH-500 & HumanEval & Cap hits & GSM8K & MATH-500 & HumanEval & Cap hits \\
\midrule
AR, run 1 & 47 & 42 & 44 & 12 & 48 & 40 & 50 & 6 \\
AR, run 2 & 47 & 42 & 45 & 10 & 47 & 43 & 50 & 4 \\
\uno{}-Half & 47 & 43 & 43 & 11 & 49 & 42 & 50 & 4 \\
\dflash{}-SF & 47 & 40 & 44 & 15 & 47 & 42 & 49 & 4 \\
\bottomrule
\end{tabular}
\end{table}

\section{Reduced-Depth Drafters}
\label{app:depth}
In this appendix, we give the skip screen that led to our structure, the other structures that we trained, and how the bridge is initialized and trained.

\subsection{Untrained Skip Screen}
Before training any bridge, we removed parts of the draft pass of \uno{}-Full and served the result without retraining (Table~\ref{tab:skip}).
With one request, each draft layer costs about 0.14\,ms of a round of about 26\,ms, so skipping a few layers saves little time, and the acceptance length decides.
Three results shaped our design.
Firstly, the first layers are essential. Skipping layers 0--7 drops $d_1$ to 0.21.
Secondly, the loss grows faster than linearly with the length of the span. Skipping layers 4--9 costs 1.7\% of $\tau$, layers 4--13 cost 5.6\%, and layers 4--19 cost more than half.
Most of the small losses are at the first draft position, because the first row skips the same layers and is no longer the verifier. For layers 4--9, $d_1$ falls from 0.962 to 0.944.
Thirdly, up to about 1.4\,ms of saved draft time, skipping parts of layers loses more $\tau$ per saved millisecond than skipping whole layers. At the largest size, skipping the MLPs of layers 4--27 loses less than skipping whole layers 4--19, but it still loses 17\% of $\tau$.
\begin{table}[htbp]
\caption{Untrained skip screen. Each row removes the listed parts from the draft pass of \uno{}-Full, without retraining and without a bridge, and serves it with int4 draft weights on one H200 with one request, on 265 development prompts. With int4 draft weights, the first row is no longer exactly the verifier, so $d_1$ is 0.962 here, against 0.987 in bf16 (Table~\ref{tab:anchor}). The $\tau$ ratio is against \uno{}-Full on the same prompts, and the last column is the draft time saved per round. Layers 3, 7, 11, \ldots, 63 are the attention layers. A mixer is the attention or GDN part of a layer without its MLP.}
\label{tab:skip}
\centering\small
\begin{tabular}{@{}lccc@{}}
\toprule
Skipped in the draft pass & $\tau$ ratio & $d_1$ & Saved (ms) \\
\midrule
nothing (\uno{}-Full) & 1.000 & 0.962 & --- \\
whole layers 4--9 & 0.983 & 0.944 & 0.81 \\
whole layers 4--11 & 0.968 & 0.932 & 1.14 \\
whole layers 4--13 & 0.944 & 0.914 & 1.37 \\
whole layers 4--19 & 0.471 & 0.375 & 2.04 \\
whole layers 0--7 & 0.336 & 0.210 & 0.79 \\
MLPs of layers 4--15 & 0.965 & 0.923 & 0.93 \\
MLPs of layers 4--27 & 0.832 & 0.808 & 1.84 \\
GDN mixers of layers 4--6, 8--10 and 12--14 & 0.971 & 0.941 & 0.52 \\
whole attention layers 7, 11, \ldots, 27 & 0.952 & 0.929 & 0.94 \\
attention mixers of layers 7, 11, \ldots, 27 & 0.955 & 0.934 & 0.44 \\
all mixers of layers 4--27 & 0.580 & 0.570 & 1.31 \\
\bottomrule
\end{tabular}
\end{table}

\subsection{Structures with a Bridge}
A bridge replaces the skipped span with the map of Eq.~\eqref{eq:bridge}, which we first fit in closed form.
On the response positions of a clean forward pass of the verifier, we collect the hidden state $h_{\mathrm{lo}}$ that enters the first skipped layer and the hidden state $h_{\mathrm{exit}}$ that enters the first kept layer after the span.
We then fit $h_{\mathrm{exit}}-h_{\mathrm{lo}}\approx[h_{\mathrm{lo}},1]\,\Theta$ on about 200 sequences by weighted ridge regression,
\begin{equation}
  \Theta=\bigl(G+\lambda\,\mathrm{diag}(G)\bigr)^{-1}C,
  \label{eq:ridge}
\end{equation}
where $G$ is the weighted Gram matrix of $[h_{\mathrm{lo}},1]$ and $C$ its weighted product with $h_{\mathrm{exit}}-h_{\mathrm{lo}}$.
Each token is weighted by the inverse mean square of its $h_{\mathrm{lo}}$, the bias is not penalized, and $\lambda$ is chosen on held-out sequences.
The penalty is relative to the diagonal of $G$, because a plain $\lambda I$ with the same $\lambda$ is orders of magnitude weaker.
A bridge-only drafter then trains the bridge alone on draft acceptance for 240 updates, with the verifier and the adapters of \uno{}-Full frozen.

Table~\ref{tab:depth} compares the structures that we trained.
Training the adapters and the bridge together, starting from \uno{}-Full's adapters, gives by far the largest gain.
For the span 4--35 with one request, the joint drafter keeps 0.870 of \uno{}-Full's $\tau$, which is $+0.0413$ $[+0.0349, +0.0476]$ above the bridge-only drafter with 240 updates and $+0.0223$ $[+0.0150, +0.0294]$ above the one with 600 updates (paired 95\% intervals).
The same recipe without a skip keeps $1.0038$ $[0.9953, 1.0122]$ of \uno{}-Full's $\tau$, so the gain comes from adapting to the skip.
The joint gain also grows with the span, to $+0.0552$ $[+0.0488, +0.0613]$ for the span 5--39.
Skipping more layers still lowers the acceptance length. The 5--39 drafter keeps 0.850 and 0.898 of \uno{}-Full's $\tau$ with 1 and 32 requests, against 0.870 and 0.912 for 4--35.
\begin{table}[htbp]
\caption{Reduced-depth drafters before the merge. Each keeps layers 0 to 3 (0 to 4 for the 5--39 drafter) and the layers after the skipped span, and replaces the span with the bridge of Eq.~\eqref{eq:bridge}. $\kappa$ is the share of \uno{}-Full's draft weights read per pass. Retention is $\tau$ relative to \uno{}-Full on the same int4 draft copy, served on one H200 with thinking on, 256 tokens and EOS ignored, with one request ($C=1$, 16 drafted tokens and 8 sibling leaves) and 32 requests ($C=32$, 4 drafted tokens). The rows are 505 development prompts, except the 4--27 drafter, which was measured on 265 of them. On 1,024 of the 1,055 suite prompts with thinking on, which the structure search did not use, the joint 4--35 drafter keeps 0.882 and 0.915, and the 4--34 bridge-only drafter 0.849 and 0.905.}
\label{tab:depth}
\centering\small
\begin{tabularx}{\linewidth}{@{}lrrYrr@{}}
\toprule
Skipped & Kept & $\kappa$ & Training & $C=1$ & $C=32$ \\
\midrule
none (\uno{}-Full) & 64 & 1.000 & --- & 1.000 & 1.000 \\
4--27 & 40 & 0.644 & bridge only & 0.921 & 0.953 \\
4--34 & 33 & 0.540 & bridge only & 0.845 & 0.900 \\
4--35 & 32 & 0.525 & bridge only, 240 updates & 0.829 & 0.896 \\
4--35 & 32 & 0.525 & bridge only, 600 updates & 0.847 & 0.902 \\
4--35 (ours) & 32 & 0.525 & joint, 300 updates & 0.870 & 0.912 \\
5--39 & 29 & 0.480 & joint & 0.850 & 0.898 \\
\bottomrule
\end{tabularx}
\end{table}

\uno{}-Half starts from the bridge of the 240-update bridge-only drafter for the span 4--35.
Three further pilots of 250 joint updates, scored in an offline replay on 416 development prompts, show how much the start and the depth matter.
These pilots excluded the development prompts from their training data. However, the earlier gated half-depth drafter, whose adapters are switched on per row and not merged into the weights, trained on the data chunk that supplied 384 of them, so comparisons with it are partly in-sample.
With a bridge from the ridge fit alone, the 32-layer pilot reached 99.6\% of that drafter's mean replayed $\tau$, which suggests that the bridge-only stage adds little. We did not test this in served throughput.
New adapters instead of \uno{}-Full's lowered the replayed $\tau$ by 8.6\% (4.087 against 4.472), although this run also changed the optimizer state, the bridge start and the learning-rate schedule.
Keeping 24 layers instead of 32 left the replayed $\tau$ 5.2\% below that of the 32-layer pilot with the same budget.
\uno{}-Half itself is trained with the settings of Table~\ref{tab:hparams}.

In served throughput on the H200, measured on 96 of the timing prompts of Appendix~\ref{app:benchmarks}, moving from the gated half-depth drafter to our retrained, merged drafter adds 1.7\%, 3.1\% and 3.0\% with 1, 8 and 32 requests.
This step changes the weights as well as the kernels, because the merged drafter's first row is trained with the adapters on. With one request, its $\tau$ is 5.68 against 5.58.
The gated drafter fuses each adapter update into the epilogue of a convolution, normalization or SiLU kernel, and without the adapter these steps fall back to stock kernels that break the chain of launches.
With the stock kernels, the merged drafter is 0.8\% slower than the gated one with one request, while with 8 and 32 requests it already matches our adapter-free kernels, so these kernels matter with one request only.

\section{Draft Precision}
\label{app:precision}
The verifier always runs in bf16, so the precision of the drafter changes only the draft pass and, through the drafted tokens, the acceptance length.
We first report the H200 results used in Section~\ref{sec:evaluation}, and then a study on a B200, where the drafter can run in NVFP4.

\subsection{H200: int4, W8A8 and bf16}
\label{app:precision-h200}
On the H200, the draft weights are quantized to int4 with GPTQ~\citep{frantar2023gptq}, in groups of 128, with damping 0.01 and with Hessians from verifier forward passes over 128 of the held-out sequences, 1,024 tokens each, and they are served with Marlin kernels.
For \uno{}-Half, we merge the adapters in FP32 first and then quantize the merged weights with the same recipe as the gated half-depth drafter, so the two int4 drafters differ only in their weights.
On the first layer, the mean relative output error of the int4 weights is 0.0556 with GPTQ against 0.0939 with round-to-nearest.

With 8 to 32 requests, a draft pass has 56 to 128 rows (160 with the earlier candidate table of Table~\ref{tab:precision-h200}), and at these sizes Marlin's int4 matrix products are slower than 8-bit ones.
The drafter therefore keeps a second copy of the same merged weights in W8A8, with 8-bit weights and activations, and uses it whenever a pass drafts more than 32 rows.
Table~\ref{tab:precision-h200} shows that int4 at every concurrency is 7--13\% slower than this rule with 8 to 32 requests, and equal with 4 requests, where both use int4.
The second copy costs memory. The W8A8 copy takes 12.70\,GB, against 6.28\,GB for the int4 copy (Table~\ref{tab:memory}).
Without it, the system would load 65.35\,GB of weights instead of 78.05\,GB, and its KV cache would hold 518k tokens instead of 403k. Since our experiments need at most about 121k tokens (Appendix~\ref{app:protocol}), the extra memory limits none of them.
\begin{table}[htbp]
\caption{Draft precision on one H200. The verifier is bf16 in every row. Upper part: throughput of \uno{}-Half in tokens/s with the int4 copy at every concurrency, against the served rule, which uses the int4 copy up to 32 draft rows per pass and the W8A8 copy above. These are tuning runs on the 48 development prompts (thinking on, 256 tokens, EOS ignored, two runs each), with an earlier candidate speculation table. Lower part: bf16 drafts against the low-bit copies. Acceptance is from the runs of Table~\ref{tab:anchor} (1,055 prompts, EOS honored, 16-token chain), where the int4 copies draft in int4 at every row count. Throughput is measured on 96 of the timing prompts (thinking on, EOS honored, 256-token cap, mean of four runs) with the served rule. We did not measure the bf16 copy of \uno{}-Half.}
\label{tab:precision-h200}
\centering\small
\begin{tabular}{@{}rrrrr@{}}
\toprule
$C$ & Draft rows & int4 everywhere & int4, then W8A8 (served) & Served / int4 \\
\midrule
4 & 28 & 618.5 & 617.2 & 0.998 \\
8 & 56 & 960.3 & 1032.2 & 1.075 \\
16 & 96 & 1404.4 & 1600.7 & 1.140 \\
32 & 160 & 1877.0 & 2159.7 & 1.151 \\
\bottomrule
\end{tabular}

\smallskip
\begin{tabular}{@{}lccccccc@{}}
\toprule
& \multicolumn{3}{c}{Acceptance} & \multicolumn{3}{c}{Tokens/s} \\
\cmidrule(lr){2-4}\cmidrule(l){5-7}
Drafter and draft weights & $d_1$, on & $\tau$, on & $\tau$, off & $C=1$ & $C=8$ & $C=32$ \\
\midrule
\uno{}-Full, bf16 (adapters on the verifier's weights) & 0.987 & 5.750 & 6.223 & 162.5 & 797.0 & 1640.5 \\
\uno{}-Half, bf16 copy & 0.857 & 4.903 & 5.298 & --- & --- & --- \\
\uno{}-Half, int4 / W8A8 & 0.854 & 4.847 & 5.227 & 243.7 & 1077.5 & 2051.8 \\
\bottomrule
\end{tabular}
\end{table}

The lower part of Table~\ref{tab:precision-h200} compares bf16 drafts with the low-bit copies.
For \uno{}-Half, int4 costs 1.1\% of $\tau$ with thinking on and 1.3\% with thinking off, and $d_1$ barely moves, from 0.857 to 0.854, because the first row no longer runs the whole verifier and its $d_1$ is already lower in bf16.
We did not measure the throughput of the bf16 copy of \uno{}-Half.
The served copy rule also holds on the evaluation prompts. With int4 at every row count, \uno{}-Half is 5.9\% $[-8.5, -3.1]$ slower with 8 requests and 10.5\% $[-11.8, -9.2]$ slower with 32 (paired 95\% intervals).
Training the adapters in 4 bits from the start, instead of quantizing a bf16-trained drafter afterwards, made no difference. The acceptance length changed by $-0.010\pm0.050$ over 48 prompts.

\subsection{B200: NVFP4}
\label{app:precision-b200}
NVFP4 is a 4-bit format of Blackwell GPUs, so on a B200 the drafter can run in 4 bits for both weights and activations.
Table~\ref{tab:precision} compares it with an int4 and fp8 draft of the gated half-depth drafter, before the merge, with the same speculation table and prompts.
With 4-bit weights and activations (W4A4), serving is 6.0\% to 13.5\% faster than the control at every concurrency from 1 to 32, while $\tau$ falls by at most 1.6\%.
With 4-bit weights and bf16 activations (W4A16), $\tau$ does not fall, but with 32 requests this format falls back to fp8 and the gain disappears.
Our B200 system therefore runs the merged drafter in NVFP4 W4A4.
\begin{table}[htbp]
\caption{Draft precision on one B200, for the gated half-depth drafter before the merge. The control is the served int4/fp8 draft. W4A4 is NVFP4 for weights and activations. W4A16 is NVFP4 weights with bf16 activations, which falls back to fp8 at 32 requests. All three use the same frozen speculation table and the same 48 prompts, with thinking on, 256 tokens and EOS ignored. Throughput is decode-only. The bracket is three times the larger spread of the repeats.}
\label{tab:precision}
\centering\small
\begin{tabularx}{\linewidth}{@{}cYcccc@{}}
\toprule
$C$ & Draft format & $\tau$ & tok/s & Round ms & Gain [noise] \\
\midrule
1 & int4/fp8 control & 5.343 & 312.7 & 16.82 & --- \\
1 & NVFP4 W4A4 & 5.259 & 348.1 & 14.92 & +11.3\% [1.9] \\
1 & NVFP4 W4A16 & 5.381 & 342.3 & 15.50 & +9.5\% [1.6] \\
8 & int4/fp8 control & 3.608 & 1286.6 & 19.76 & --- \\
8 & NVFP4 W4A4 & 3.552 & 1393.6 & 17.38 & +8.3\% [3.2] \\
8 & NVFP4 W4A16 & 3.611 & 1404.3 & 18.05 & +9.1\% [5.9] \\
32 & int4/fp8 control & 3.588 & 3387.4 & 27.22 & --- \\
32 & NVFP4 W4A4 & 3.564 & 3589.9 & 25.98 & +6.0\% [3.8] \\
32 & W4A16, fp8 fallback & 3.583 & 3435.8 & 26.74 & +1.4\% [2.8] \\
\bottomrule
\end{tabularx}
\end{table}

\section{Evaluation Suite and Complete Results}
\label{app:benchmarks}

\subsection{Prompt Sets}
Our prompts come from 22 public prompt sets, as collected in an evaluation suite of Speculators, a library for speculative decoding~\citep{redhat2025speculators}.
The version of this suite that we used is not public, so Table~\ref{tab:suite} names the original source of each set.
We take 50 prompts from each set, except for the two AIME sets, with 30 each, and one retrieval set, with 45.
This gives 1,055 prompts in seven categories.

Table~\ref{tab:suite} also gives the acceptance length of \uno{}-Full and \dflash{} on each set, from an earlier measurement with EOS ignored.
\uno{}-Full commits more tokens per round on every set and in both modes, by a factor of 1.25 to 1.79 with thinking on and 1.12 to 1.78 with thinking off.
\begin{table}[htbp]
\caption{The 22 prompt sets of the evaluation suite and the acceptance length $\tau$ of \uno{}-Full and \dflash{} on each, pooled over the prompts of the set. These values are from an earlier measurement with one H200, one request, bf16 drafts, exactly 256 generated tokens with EOS ignored, \uno{}-Full with a 16-token chain and \dflash{} with 7 drafted tokens. The two drafters were measured in separate runs on the same prompts. Two sets render HumanEval in different formats, and two are AIME 2024 and AIME 2026. The 192-prompt timing subset S192 takes code 46, math 38, chat 27, tool use 27, retrieval 27, multilingual 18 and science 9 prompts.}
\label{tab:suite}
\centering\small
\setlength{\tabcolsep}{4.5pt}%
\begin{tabular}{@{}lllrcccc@{}}
\toprule
 & & & & \multicolumn{2}{c}{Thinking on} & \multicolumn{2}{c}{Thinking off} \\
\cmidrule(lr){5-6}\cmidrule(l){7-8}
Category & Prompt set & Source & $n$ & \uno{}-Full & \dflash{} & \uno{}-Full & \dflash{} \\
\midrule
Math & aime & AIME 2024 & 30 & 6.444 & 4.764 & 6.252 & 5.564 \\
 & aime26 & AIME 2026 (MathArena) & 30 & 5.712 & 4.335 & 6.925 & 6.005 \\
 & gsm8k & GSM8K & 50 & 7.316 & 4.643 & 8.342 & 6.006 \\
 & math500 & MATH-500 & 50 & 7.154 & 5.009 & 7.420 & 6.156 \\
 & math\_reasoning & RedHatAI speculator benchmarks & 50 & 6.099 & 3.417 & 7.015 & 5.013 \\
Code & HumanEval & RedHatAI speculator benchmarks & 50 & 5.517 & 4.385 & 7.631 & 4.291 \\
 & humaneval & OpenAI HumanEval & 50 & 6.564 & 5.042 & 7.883 & 4.561 \\
 & livecodebench & LiveCodeBench v6 & 50 & 4.834 & 3.711 & 6.200 & 4.702 \\
 & mbpp & MBPP & 50 & 5.217 & 3.969 & 5.683 & 3.437 \\
 & speed-coding & SPEED-Bench & 50 & 5.076 & 4.076 & 7.360 & 5.037 \\
Science & gpqa & GPQA Diamond & 50 & 6.845 & 4.679 & 5.390 & 4.653 \\
Chat & mt-bench & MT-Bench, first turn & 50 & 4.922 & 3.640 & 4.573 & 3.449 \\
 & speed-qa & SPEED-Bench & 50 & 4.496 & 3.354 & 4.203 & 3.113 \\
 & speed-writing & SPEED-Bench & 50 & 4.923 & 3.716 & 4.005 & 3.151 \\
Tool use & bfcl & BFCL v3 (AST) & 50 & 5.860 & 3.831 & 5.163 & 3.152 \\
 & swe-bench-pro & SWE-bench Pro & 50 & 5.530 & 3.891 & 5.335 & 4.718 \\
 & tool\_call & RedHatAI speculator benchmarks & 50 & 4.520 & 3.325 & 5.178 & 3.158 \\
Multilingual & speed-multilingual & SPEED-Bench & 50 & 6.497 & 4.461 & 5.286 & 3.234 \\
 & translation & RedHatAI speculator benchmarks & 50 & 6.209 & 4.562 & 4.588 & 2.746 \\
Retrieval & rag & RedHatAI speculator benchmarks & 45 & 5.526 & 3.893 & 5.469 & 3.865 \\
 & speed-rag & SPEED-Bench & 50 & 5.223 & 3.616 & 6.099 & 3.751 \\
 & summarization & RedHatAI speculator benchmarks & 50 & 4.558 & 3.569 & 4.623 & 3.430 \\
\midrule
All & & & 1,055 & 5.549 & 4.003 & 5.662 & 3.949 \\
\bottomrule
\end{tabular}
\end{table}

With EOS ignored, an output that ends early continues after its end, and this inflates the ratio.
On the 802 prompts with thinking on and the 537 with thinking off whose AR output reaches 256 tokens without EOS, the earlier ratio of \uno{}-Full to \dflash{} falls from 1.386 to 1.326 with thinking on, and from 1.434 to 1.256 with thinking off.
Section~\ref{sec:acceptance} therefore measures $\tau$ with EOS honored.
With EOS honored, the choice of prompts changes $\tau$ little.
On the same prompts, \dflash{} commits 4.294 and 4.831 tokens per round with thinking on and off, against 4.355 and 4.894 on all prompts, and \uno{}-Half commits 4.734 and 5.054, against 4.847 and 5.227.

Table~\ref{tab:category} gives $\tau$ with EOS honored by category. Our result files do not break it down by prompt set.
\uno{}-Full leads \dflash{} in every category and in both modes, by a factor of 1.25 to 1.43 with thinking on and 1.13 to 1.42 with thinking off.
\uno{}-Half, at its served 16-token chain, leads in every category with thinking on, by 1.04 to 1.20, but with thinking off it trails slightly in science and tool use.
At a matched chain of 7 tokens, it is ahead of \dflash{} in only three categories with thinking on and in two with thinking off, and 6\% behind overall with thinking off.
\begin{table}[htbp]
\caption{Acceptance length $\tau$ by category on the 1,055 prompts, with EOS honored and at most 256 generated tokens (one H200, measured with 16 requests). Each drafter drafts a forced chain without sibling leaves: \dflash{} 7 tokens, and the \uno{} drafters 16 tokens or, in the last column of each mode, 7. These are the runs of Table~\ref{tab:anchor}.}
\label{tab:category}
\centering\small
\begin{tabular}{@{}lrcccccccc@{}}
\toprule
& & \multicolumn{4}{c}{Thinking on} & \multicolumn{4}{c}{Thinking off} \\
\cmidrule(lr){3-6}\cmidrule(l){7-10}
& & \dflash{} & \uno{}-Full & \multicolumn{2}{c}{\uno{}-Half, int4} & \dflash{} & \uno{}-Full & \multicolumn{2}{c}{\uno{}-Half, int4} \\
Category & $n$ & $K=7$ & bf16, $K=16$ & $K=16$ & $K=7$ & $K=7$ & bf16, $K=16$ & $K=16$ & $K=7$ \\
\midrule
Math & 210 & 5.193 & 7.226 & 6.182 & 5.123 & 6.092 & 7.482 & 6.325 & 5.311 \\
Code & 250 & 4.326 & 5.446 & 4.487 & 4.121 & 6.375 & 8.846 & 7.654 & 5.877 \\
Science & 50 & 4.839 & 6.912 & 5.800 & 4.948 & 4.680 & 5.335 & 4.564 & 4.229 \\
Chat & 150 & 3.682 & 4.753 & 3.943 & 3.642 & 3.424 & 4.250 & 3.444 & 3.330 \\
Tool use & 150 & 3.920 & 5.486 & 4.683 & 4.224 & 5.162 & 5.856 & 5.118 & 4.542 \\
Multilingual & 100 & 4.739 & 6.490 & 5.579 & 4.762 & 3.837 & 5.454 & 4.515 & 4.054 \\
Retrieval & 145 & 4.276 & 5.364 & 4.636 & 4.266 & 4.180 & 5.570 & 4.635 & 4.294 \\
\midrule
All & 1,055 & 4.355 & 5.750 & 4.847 & 4.331 & 4.894 & 6.223 & 5.227 & 4.602 \\
\bottomrule
\end{tabular}
\end{table}

Table~\ref{tab:position} shows where these differences come from, at the matched chain of 7 tokens.
\uno{}-Full gets the first draft token right far more often than \dflash{} (Section~\ref{sec:uno-round}).
After the first position, both accept each further token at a similar rate, between 0.78 and 0.85 of the rounds that reached it for \uno{}-Full and between 0.80 and 0.83 for \dflash{}.
\uno{}-Half keeps part of the first-token lead, with $d_1$ of 0.864, but at positions 2 to 6 it accepts each further token slightly less often than \dflash{}, so at a matched block its $\tau$ is about the same as \dflash{}'s with thinking on, 4.331 against 4.355.
With thinking off, \dflash{} accepts each further token in 0.84 to 0.88 of the rounds that reached it, against 0.80 to 0.84 for \uno{}-Half, and it leads by 4.894 to 4.602.
The lead of \uno{}-Half with one or two requests therefore comes from the longer block, which half depth makes affordable.
\begin{table}[htbp]
\caption{Acceptance by draft position at a matched chain of 7 drafted tokens, on the runs of Table~\ref{tab:category}. Each value is $a_j$, the share of rounds that accept the $j$-th draft token (Eq.~\eqref{eq:survival}), and $\tau=1+\sum_j a_j$.}
\label{tab:position}
\centering\small
\begin{tabular}{@{}llcccccccc@{}}
\toprule
Drafter & Thinking & $a_1=d_1$ & $a_2$ & $a_3$ & $a_4$ & $a_5$ & $a_6$ & $a_7$ & $\tau$ \\
\midrule
\dflash{} & on & 0.831 & 0.668 & 0.538 & 0.432 & 0.352 & 0.291 & 0.242 & 4.355 \\
\dflash{} & off & 0.858 & 0.721 & 0.608 & 0.519 & 0.450 & 0.393 & 0.345 & 4.894 \\
\uno{}-Full, bf16 & on & 0.989 & 0.774 & 0.618 & 0.494 & 0.407 & 0.340 & 0.290 & 4.912 \\
\uno{}-Full, bf16 & off & 0.994 & 0.813 & 0.666 & 0.546 & 0.455 & 0.387 & 0.335 & 5.196 \\
\uno{}-Half, int4 & on & 0.864 & 0.677 & 0.530 & 0.418 & 0.336 & 0.276 & 0.230 & 4.331 \\
\uno{}-Half, int4 & off & 0.893 & 0.719 & 0.571 & 0.460 & 0.378 & 0.315 & 0.265 & 4.602 \\
\bottomrule
\end{tabular}
\end{table}

\subsection{Development and Timing Prompts}
We tune on 48 development prompts, two from each prompt set and four more, drawn with a fixed seed, with thinking on, 256 generated tokens and EOS ignored.
They come from the 1,055-prompt suite, so our acceptance lengths on all 1,055 prompts include them.
We measure throughput and round cost on 192 other prompts, drawn in proportion to the seven categories, with at most 4,096 prompt tokens.
They share no prompt with the development prompts and no token sequence with the 48 prompts of our earlier builds.

Each system runs the 192 prompts with thinking on and then with thinking off, rendered with the verifier's thinking-on and thinking-off chat templates, as four groups of 48 prompts run back to back, with EOS honored, at most 256 generated tokens and prefix caching disabled.
Requests are admitted continuously. All prompts are submitted at once, and the engine keeps at most $C$ of them active.
With 32 requests, we shuffle two copies of each group together, so that every run has at least three full waves.
For each concurrency, the systems run in a fixed order and then in the reverse order, twice, so each system runs four times.
Each of the four passes shuffles the order of the groups, and of the prompts inside each group, with its own seed, and all systems of a pass see the same order.
For each ratio, we report the mean of the four per-pass log-ratios with a $t$ interval with 3 degrees of freedom, and the ratio on each group of 48 prompts, which shows the spread from prompt sampling.
The interval covers the timing noise of four runs on fixed prompts. Between sessions, the same ratio moved by up to 1.3 points.
Whole-run throughput includes the prefill and the final drain, when fewer than $C$ requests remain.
We therefore also report the throughput over the active window, from the first token of the first request to the end of the $(N-C+1)$-th request, with the tokens of each request spread evenly over its decoding time.
Counting only the time when all $C$ requests are active changes the ratios of \uno{}-Half to both \dflash{} baselines by at most 1.5 points.
Its ratios to AR decoding change more, by up to 18 points with 16 requests.

To choose the generation cap, we ran AR decoding with a cap of 4,096 tokens on 48 further prompts with 8 requests.
With thinking on, 85\%, 46\%, 40\% and 31\% of the outputs reached 256, 1,024, 2,048 and 4,096 tokens, with a mean length of 1,806 tokens.
With thinking off, the shares were 52\%, 23\%, 10\% and 8\%, with a mean of 773 tokens.
Table~\ref{tab:lengths} gives the share of outputs that reach the 256-token cap on the 192 prompts.
Longer answers keep the direction of our results and widen the gap at high concurrency.
In a smaller check with two runs on another H200 and at most 1,024 generated tokens, where 38\% of the answers still reach the limit, \uno{}-Half as served, with its sibling leaves, is 6.6\% faster than the chain of \dflash{}-SF with one request, as with 256 tokens (6.7\%).
With 32 requests, it is 10.7\% slower, against 7.9\% with 256 tokens, because the throughput of \dflash{}-SF rises more with longer answers, from 2,238 to 2,641 tokens/s, than that of \uno{}-Half, from 2,060 to 2,358.
\begin{table}[htbp]
\caption{Output lengths on the 192 timing prompts with a 256-token cap and EOS honored, as the range over $C=1$ to 32 in the runs of Table~\ref{tab:throughput}. Cap hits is the share of outputs that reach 256 tokens. All systems verify greedily against the same bf16 verifier.}
\label{tab:lengths}
\centering\small
\begin{tabular}{@{}lcccc@{}}
\toprule
& \multicolumn{2}{c}{Thinking on} & \multicolumn{2}{c}{Thinking off} \\
\cmidrule(lr){2-3}\cmidrule(l){4-5}
System & Cap hits (\%) & Mean length & Cap hits (\%) & Mean length \\
\midrule
AR & 73.3--74.7 & 230.0--231.1 & 47.8--48.3 & 179.9--180.3 \\
\dflash{} & 73.4--74.7 & 230.2--230.7 & 47.1--47.8 & 179.1--180.4 \\
\dflash{}-SF & 73.8--74.6 & 230.0--231.2 & 47.0--47.8 & 179.2--180.2 \\
\uno{}-Half & 73.9--74.7 & 230.0--230.8 & 47.3--48.4 & 179.8--180.8 \\
MTP-SF & 73.7--75.0 & 229.7--230.5 & 47.4--48.0 & 179.3--180.7 \\
\bottomrule
\end{tabular}
\end{table}

\subsection{Tuning}
Table~\ref{tab:spec-sweep} shows how we chose the speculation table of Section~\ref{sec:budget}, and Table~\ref{tab:k-sweep} how we chose the number of drafted tokens of both \dflash{} baselines.
Both use only the development prompts and were fixed before any evaluation run.
For each range of active requests, the candidate with the highest throughput at the matching concurrency wins, and ties within 0.5\% go to the shorter block.
The assembled table drafts 16 tokens with 8 leaves for 1--2 requests, 7 tokens for 3--8, 6 for 9--16 and 4 for 17 or more.
It is the same as the table that we found earlier on a B200, and it is 3.0\% faster than our earlier H200 table on average over 1 to 32 requests.
On 96 of the timing prompts, which the tuning never saw, the earlier table is 10.5\% $[-11.6, -9.5]$ slower with 8 requests, and the two tables are equal with 32, where they draft the same 4 tokens.
\dflash{} is fastest with 7 or 11 drafted tokens with few requests and with 4 at 32 requests, and with each version at its best $K$, our state-free verification makes it 3.3\% to 10.4\% faster on the tuning prompts and up to 8\% faster on the evaluation prompts with thinking on.
We tune with thinking on and use the same values with thinking off.
With thinking off and one request, stock \dflash{} with 11 drafted tokens is therefore 1.5\% faster than \dflash{}-SF with 7 (246.7 against 243.0 tokens/s), so there the lead of \uno{}-Half's tree over the faster baseline is 1.0\% rather than 2.6\%.
\begin{table}[htbp]
\caption{Tuning the speculation table of \uno{}-Half on the 48 development prompts (one H200, thinking on, 256 tokens, EOS ignored, two runs each). Each candidate table gives the drafted tokens and sibling leaves for 1--2, 3--8, 9--16 and 17 or more active requests. T5 is the earlier table. Each cell gives tokens/s over the whole run and $\tau$. For each range, the shape with the highest throughput at the matching concurrency wins, and ties within 0.5\% go to the shorter block. Bold marks the winning shape. With one or two requests, every candidate except T2 drafts 16 tokens with 8 leaves, which we keep. With 32 requests, T3 and T5 both draft 4 tokens.}
\label{tab:spec-sweep}
\centering\small
\begin{tabular}{@{}rccccc@{}}
\toprule
& T1 & T2 & T3 & T4 & T5 \\
$C$ & 16/8, 8, 7, 6 & 16/4, 7, 6, 5 & 16/8, 6, 5, 4 & 16/8, 5, 4, 3 & 16/8, 4, 4, 4 \\
\midrule
1 & 240.0 / 5.356 & 239.3 / 5.272 & --- & 241.1 / 5.356 & 240.0 / 5.356 \\
2 & 377.3 / 5.364 & 378.7 / 5.254 & --- & 377.8 / 5.355 & 381.4 / 5.366 \\
4 & 611.1 / 4.498 & \textbf{618.1} / 4.374 & 601.8 / 4.190 & 572.0 / 3.912 & 578.7 / 3.620 \\
8 & 983.2 / 4.549 & \textbf{1023.1} / 4.399 & 1006.1 / 4.178 & 968.3 / 3.923 & 947.9 / 3.585 \\
16 & 1551.0 / 4.322 & \textbf{1595.2} / 4.180 & 1545.4 / 3.916 & 1554.1 / 3.615 & 1553.8 / 3.604 \\
32 & 2133.2 / 4.193 & 2148.8 / 3.944 & \textbf{2226.1} / 3.614 & 2211.4 / 3.210 & \textbf{2223.5} / 3.608 \\
\bottomrule
\end{tabular}
\end{table}

\begin{table}[htbp]
\caption{Tuning the number of drafted tokens $K$ of \dflash{} (stock verification) and \dflash{}-SF (our state-free verification) on the 48 development prompts (one H200, thinking on, 256 tokens, EOS ignored, two runs each). Each cell gives tokens/s over the whole run and $\tau$. Bold marks the best $K$ at each concurrency, which the evaluation uses. A dash marks a $K$ that we did not screen at that concurrency.}
\label{tab:k-sweep}
\centering\small
\begin{tabular}{@{}lrccccc@{}}
\toprule
& $C$ & $K=4$ & $K=5$ & $K=6$ & $K=7$ & $K=11$ \\
\midrule
\dflash{} & 1 & 185.0 / 3.51 & --- & --- & 213.7 / 4.22 & \textbf{215.1} / 4.64 \\
 & 2 & 332.1 / 3.52 & --- & --- & \textbf{369.6} / 4.16 & 365.6 / 4.64 \\
 & 4 & 588.1 / 3.51 & 604.2 / 3.82 & 620.9 / 4.01 & \textbf{634.1} / 4.20 & --- \\
 & 8 & 987.1 / 3.49 & 982.5 / 3.75 & 991.7 / 4.02 & \textbf{1046.9} / 4.28 & --- \\
 & 16 & 1576.9 / 3.47 & 1617.5 / 3.79 & \textbf{1670.5} / 4.05 & 1597.1 / 4.18 & --- \\
 & 32 & \textbf{2256.9} / 3.49 & 2244.4 / 3.78 & 2193.0 / 4.07 & 2091.1 / 4.11 & --- \\
\midrule
\dflash{}-SF & 1 & 184.9 / 3.46 & --- & --- & \textbf{222.2} / 4.25 & 214.0 / 4.61 \\
 & 2 & 334.2 / 3.50 & --- & --- & \textbf{386.5} / 4.24 & 364.6 / 4.62 \\
 & 4 & 595.8 / 3.50 & 619.8 / 3.77 & 641.0 / 4.02 & \textbf{662.1} / 4.23 & --- \\
 & 8 & 1021.8 / 3.50 & 1056.7 / 3.78 & 1064.3 / 4.03 & \textbf{1087.1} / 4.19 & --- \\
 & 16 & 1714.9 / 3.53 & 1680.4 / 3.76 & 1698.2 / 4.01 & \textbf{1750.4} / 4.22 & --- \\
 & 32 & \textbf{2490.6} / 3.53 & 2404.3 / 3.81 & 2380.7 / 4.04 & 2347.3 / 4.23 & --- \\
\bottomrule
\end{tabular}
\end{table}

\subsection{Complete Throughput}
Table~\ref{tab:throughput} gives the throughput of AR decoding, \dflash{}, \dflash{}-SF, \uno{}-Half and MTP-SF in both modes, and Table~\ref{tab:ratios} gives the ratio of \uno{}-Half to \dflash{}-SF over the whole run and over the active window.
Chain against chain, \uno{}-Half is slower than \dflash{}-SF at every concurrency, by 4\% with one request and 5--9\% with 2 to 32 requests with thinking on, and by 6\% and 6--10\% with thinking off. Against the chain of \dflash{}-SF, which uses our verify kernel, \uno{}-Half as served, with its sibling leaves, is 6.7\% faster with one request and thinking on, and 2.6\% faster with thinking off.
MTP-SF is 7--30\% slower than \uno{}-Half with up to 16 requests and thinking on, compared through \dflash{}-SF, because the two ran in different sessions. With 32 requests, a direct comparison finds them on par with thinking on ($+1.4\%$ $[+0.1, +2.8]$ for MTP-SF), while with thinking off MTP-SF is 4.2\% faster.
\begin{table}[htbp]
\caption{Complete throughput in tokens/s on one H200, on the 192 timing prompts with at most 256 generated tokens and EOS honored, over the whole run including prefill. Each value is the mean of four runs. DF2 is \dflash{} with the stock verification of vLLM and DF2-SF with ours, each with its best $K$ at each $C$ (Table~\ref{tab:k-sweep}). MTP-SF drafts 5, 5, 4, 4, 4 and 3 tokens at $C=1$ to 32. As served, \uno{}-Half verifies 16 drafted tokens with 8 sibling leaves at $C=1$ and 2. The two rows marked ``chain'' come from a separate session with its own DF2-SF run, and give \uno{}-Half as a chain of 12 drafted tokens, its best chain on the development prompts. Table~\ref{tab:ratios} compares them with the DF2-SF run of the same session. From 4 requests up, \uno{}-Half runs chains, with int4 weights up to 32 draft rows and W8A8 above.}
\label{tab:throughput}
\centering\footnotesize
\setlength{\tabcolsep}{3pt}
\begin{tabular}{@{}lrrrrrrrrrr@{}}
\toprule
& \multicolumn{5}{c}{Thinking on} & \multicolumn{5}{c}{Thinking off} \\
\cmidrule(lr){2-6}\cmidrule(l){7-11}
$C$ & AR & DF2 & DF2-SF & Half & MTP-SF & AR & DF2 & DF2-SF & Half & MTP-SF \\
\midrule
1 & 65.0 & 215.3 & 221.0 & 235.8 & 167.4 & 64.8 & 246.7 & 243.0 & 249.2 & 190.7 \\
2 & 123.7 & 395.1 & 402.4 & 396.4 & 310.5 & 122.8 & 421.5 & 434.0 & 416.3 & 351.0 \\
4 & 233.4 & 683.0 & 700.0 & 637.7 & 554.4 & 228.2 & 714.9 & 735.0 & 658.7 & 606.8 \\
8 & 415.6 & 1066.4 & 1113.2 & 1054.2 & 922.3 & 400.9 & 1098.8 & 1128.8 & 1056.5 & 987.4 \\
16 & 737.6 & 1535.9 & 1660.0 & 1522.1 & 1438.7 & 649.2 & 1523.1 & 1598.9 & 1447.9 & 1454.9 \\
32 & 1267.7 & 2154.5 & 2237.5 & 2059.8 & 2098.8 & 1124.0 & 2051.8 & 2107.2 & 1954.8 & 2044.1 \\
\midrule
1, chain & --- & --- & 223.2 & 215.3 & --- & --- & --- & 244.5 & 230.1 & --- \\
2, chain & --- & --- & 407.9 & 375.0 & --- & --- & --- & 440.0 & 399.6 & --- \\
\bottomrule
\end{tabular}
\end{table}

\begin{table}[htbp]
\caption{Throughput of \uno{}-Half relative to \dflash{}-SF, in percent, on the runs of Table~\ref{tab:throughput}. Whole run is the paired gain with its 95\% interval over the four runs. Groups gives the range of the gain over the four groups of 48 prompts. Active window counts only the time while $C$ requests are active. At $C=1$ and 2, the rows marked ``served'' use the sibling leaves of \uno{}-Half, and the rows marked ``chain'' compare chains.}
\label{tab:ratios}
\centering\footnotesize
\setlength{\tabcolsep}{3.5pt}
\begin{tabular}{@{}lllrllr@{}}
\toprule
& \multicolumn{3}{c}{Thinking on} & \multicolumn{3}{c}{Thinking off} \\
\cmidrule(lr){2-4}\cmidrule(l){5-7}
$C$ & Whole run [interval] & Groups & Active & Whole run [interval] & Groups & Active \\
\midrule
1, served & $+6.71$ $[+5.93, +7.50]$ & $+3.8$ to $+11.5$ & $+6.72$ & $+2.59$ $[+2.02, +3.16]$ & $-0.8$ to $+4.2$ & $+2.59$ \\
1, chain & $-3.55$ $[-4.44, -2.66]$ & $-4.1$ to $-3.1$ & $-3.57$ & $-5.86$ $[-6.77, -4.95]$ & $-9.4$ to $-3.0$ & $-5.84$ \\
2, served & $-1.49$ $[-1.95, -1.02]$ & $-4.6$ to $+1.8$ & $-1.60$ & $-4.08$ $[-4.86, -3.29]$ & $-7.7$ to $-2.2$ & $-4.22$ \\
2, chain & $-8.06$ $[-8.38, -7.75]$ & $-8.8$ to $-7.2$ & $-8.08$ & $-9.20$ $[-11.39, -6.95]$ & $-11.9$ to $-7.3$ & $-9.08$ \\
4 & $-8.91$ $[-9.74, -8.07]$ & $-9.3$ to $-8.2$ & $-9.14$ & $-10.38$ $[-11.97, -8.76]$ & $-12.2$ to $-8.7$ & $-10.68$ \\
8 & $-5.30$ $[-6.84, -3.74]$ & $-7.1$ to $-3.9$ & $-5.06$ & $-6.39$ $[-8.32, -4.42]$ & $-8.2$ to $-5.3$ & $-6.32$ \\
16 & $-8.29$ $[-10.68, -5.82]$ & $-9.2$ to $-7.2$ & $-8.49$ & $-9.44$ $[-10.05, -8.82]$ & $-11.6$ to $-7.7$ & $-10.93$ \\
32 & $-7.94$ $[-9.34, -6.52]$ & $-9.0$ to $-7.4$ & $-8.51$ & $-7.23$ $[-8.25, -6.20]$ & $-8.8$ to $-5.8$ & $-6.12$ \\
\bottomrule
\end{tabular}
\end{table}

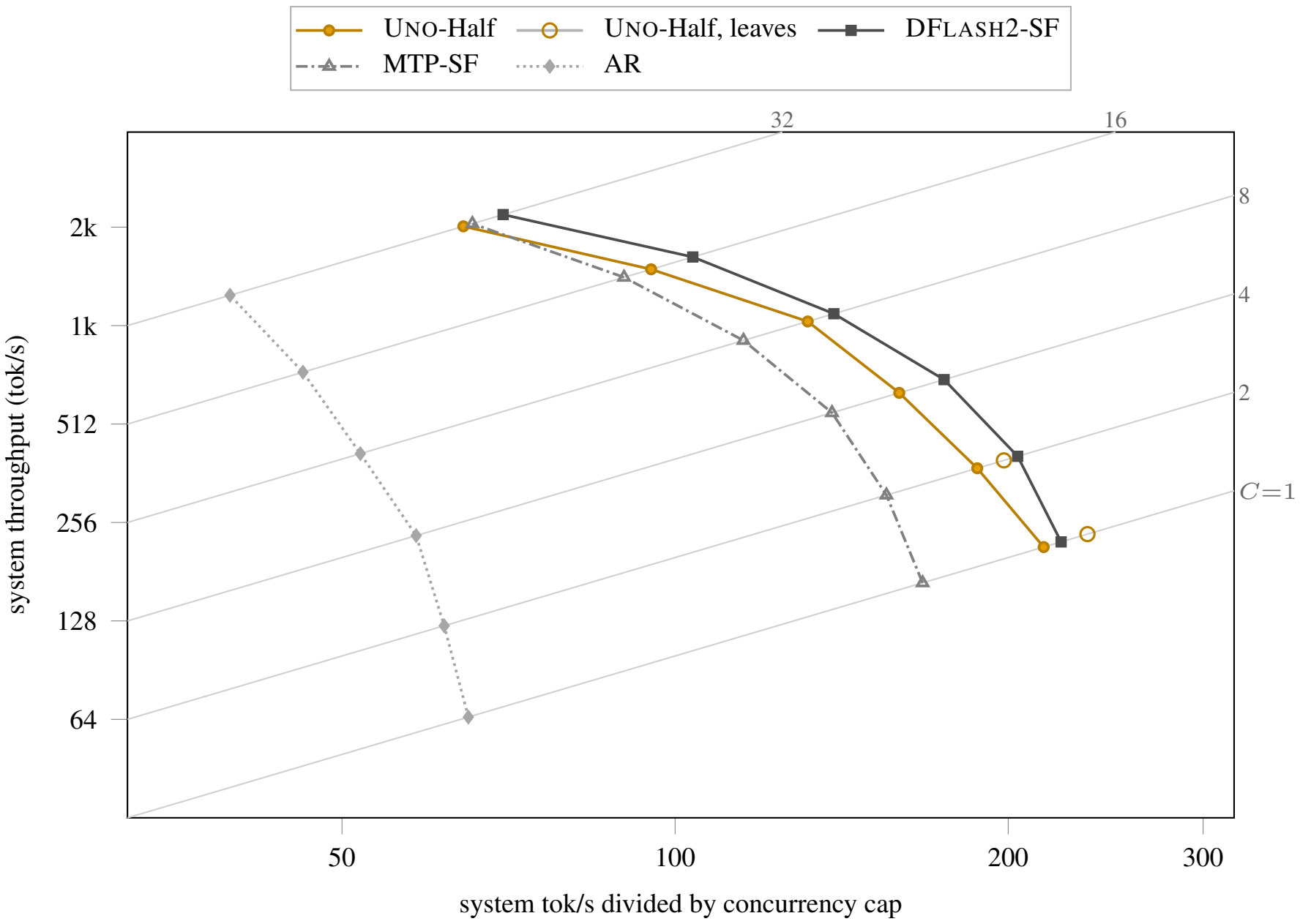
\begin{figure}[t]
  \centering
  \pgfplotstableread{
C   ar      df2     dfsf    full    half    served  mtp
1   65.04   215.25  223.25  209.37  215.31  235.84  167.36
2   123.70  395.13  407.94  346.42  375.04  396.43  310.46
4   233.39  683.00  700.05  566.6   637.69  nan     554.43
8   415.58  1066.45 1113.19 939.1   1054.23 nan     922.29
16  737.64  1535.87 1659.99 1349.3  1522.11 nan     1438.67
32  1267.73 2154.51 2237.54 1833.7  2059.80 nan     2098.82
}\tpdata
\definecolor{unoDrf}{RGB}{230,159,0}
\colorlet{unoDrfLine}{unoDrf!80!black}
\pgfplotsset{
  tpHalf/.style={draw=unoDrfLine, mark=*, mark options={fill=unoDrf, draw=unoDrfLine}},
  tpServed/.style={draw=none, mark=o, mark size=1.8pt, mark options={draw=unoDrfLine, line width=0.6pt}},
  tpFull/.style={draw=unoDrfLine, densely dashed, mark=triangle*, mark size=1.6pt,
    mark options={solid, fill=white, draw=unoDrfLine}},
  tpDFSF/.style={draw=black!70, mark=square*, mark size=1.1pt, mark options={fill=black!70, draw=black!70}},
  tpDF/.style={draw=black!45, densely dashed, mark=square, mark size=1.1pt, mark options={solid, draw=black!45}},
  tpMTP/.style={draw=black!50, densely dashdotted, mark=triangle, mark size=1.6pt, mark options={solid, draw=black!50}},
  tpAR/.style={draw=black!35, densely dotted, mark=diamond*, mark size=1.4pt,
    mark options={solid, fill=black!35, draw=black!35}},
  tpRay/.style={draw=black!18, line width=0.4pt, forget plot},
  /tikz/tpRayLabel/.style={font=\tiny, text=black!60, inner sep=1pt},
}
\begin{tikzpicture}
\begin{axis}[
  scale only axis, width=100mm, height=62mm,%
  xmode=log, ymode=log, log basis x=2, log basis y=2,
  xmin=32, xmax=320, ymin=32, ymax=4000,
  xtick={50,100,200,300}, xticklabels={50,100,200,300},
  ytick={64,128,256,512,1024,2048,4096}, yticklabels={64,128,256,512,1k,2k,4k},
  xlabel={system tok/s divided by concurrency cap},
  ylabel={system throughput (tok/s)},
  tick label style={font=\scriptsize},
  label style={font=\scriptsize},
  tick align=outside, tick pos=left,
  every axis plot/.append style={line width=0.7pt, mark size=1.2pt},
  clip=false,%
  legend columns=3,%
  legend style={at={(0.5,1.06)}, anchor=south, font=\scriptsize, column sep=3pt,
    draw=black!30, fill=white, inner sep=1pt, row sep=-1pt},
  legend cell align=left,
]
\addplot[tpRay, domain=32:320, samples=2] {x}   node[tpRayLabel, pos=1, anchor=west] {$C{=}1$};
\addplot[tpRay, domain=32:320, samples=2] {2*x} node[tpRayLabel, pos=1, anchor=west] {2};
\addplot[tpRay, domain=32:320, samples=2] {4*x} node[tpRayLabel, pos=1, anchor=west] {4};
\addplot[tpRay, domain=32:320, samples=2] {8*x} node[tpRayLabel, pos=1, anchor=west] {8};
\addplot[tpRay, domain=32:250, samples=2] {16*x} node[tpRayLabel, pos=1, anchor=south] {16};
\addplot[tpRay, domain=32:125, samples=2] {32*x} node[tpRayLabel, pos=1, anchor=south] {32};
\addplot[tpHalf] table[x expr=\thisrow{half}/\thisrow{C}, y=half] {\tpdata};
\addlegendentry{\uno{}-Half}
\addplot[tpServed, unbounded coords=discard] table[x expr=\thisrow{served}/\thisrow{C}, y=served] {\tpdata};
\addlegendentry{\uno{}-Half, leaves}
\addplot[tpDFSF] table[x expr=\thisrow{dfsf}/\thisrow{C}, y=dfsf] {\tpdata};
\addlegendentry{\dflash{}-SF}
\addplot[tpMTP] table[x expr=\thisrow{mtp}/\thisrow{C}, y=mtp] {\tpdata};
\addlegendentry{MTP-SF}
\addplot[tpAR] table[x expr=\thisrow{ar}/\thisrow{C}, y=ar] {\tpdata};
\addlegendentry{AR}
\end{axis}
\end{tikzpicture}
  \caption{Throughput on one H200 with thinking on, on 192 prompts with at most 256 generated tokens and EOS honored. Each point is one concurrency cap $C$ from 1 to 32. We define the throughput per request as the system throughput divided by $C$, so the gray rays mark constant $C$. \dflash{}-SF and MTP-SF use their best number of drafted tokens at each $C$. The \uno{}-Half line shows chains, and open circles show \uno{}-Half as served, with sibling leaves.}
  \label{fig:throughput}
\end{figure}

Figure~\ref{fig:throughput} plots the system throughput against the throughput per request with thinking on.

\section{Draft-Pass Profile}
\label{app:draft-profile}
To see where the draft time of \uno{}-Half goes, we profile its draft pass and that of \dflash{}-SF by class of operation (Table~\ref{tab:draft-profile}).
Both systems run as served, each on one H200, on the 48 development prompts with thinking on, 128 generated tokens with EOS ignored and closed batches.
We trace every node of the CUDA graphs with Nsight Systems and keep only the decode steps in which every request is active, which are 113, 42 and 21 steps with 1, 8 and 32 requests.
The draft pass runs as a chain of kernels with programmatic dependent launch, so consecutive kernels overlap.
We therefore charge each kernel only its exclusive time, the part after every earlier kernel has finished, so that the times add up to the time the GPU is busy.
These runs use another H200 and other prompts than the round-cost probes of Table~\ref{tab:roundcost}, but the draft pass agrees with them within 1\%. It takes 4.27, 6.18 and 8.87\,ms for \uno{}-Half against 4.27, 6.23 and 8.95\,ms, and 1.98, 2.13 and 2.63\,ms for \dflash{}-SF against 1.99, 2.14 and 2.61\,ms.
\begin{table}[htbp]
\caption{The draft pass by class of operation on one H200, in exclusive ms per pass, on the 48 development prompts (thinking on, 128 generated tokens with EOS ignored, closed batches), with Nsight Systems. Each kernel is charged only the time after every earlier kernel has finished, so the classes add up to the busy time. Label U: only the drafter of \uno{}-Half has the operation; G: generic; Q: a quantized matrix product or head, which \dflash{} could use only by quantizing its drafter. Upper part: \uno{}-Half as served, with the int4 copy at one request and the W8A8 copy above 32 draft rows. Attention includes its gate, qk-norm, RoPE and cache write. Lower part: \dflash{}-SF, in bf16, with 7 drafted tokens at 1 and 8 requests and 4 at 32.}
\label{tab:draft-profile}
\centering\small
\begin{tabular}{@{}llrrr@{}}
\toprule
& & $C=1$ & $C=8$ & $C=32$ \\
Operation class of \uno{}-Half & Label & 16 rows, int4 & 56 rows, W8A8 & 128 rows, W8A8 \\
\midrule
Matrix products of the draft layers & Q & 2.818 & 3.735 & 4.335 \\
Activation quantization (W8A8 only) & Q & --- & 0.507 & 0.613 \\
fp8 output head & Q & 0.336 & 0.490 & 1.061 \\
GDN & U & 0.209 & 0.453 & 1.445 \\
Short convolution & U & 0.197 & 0.155 & 0.236 \\
Attention over the committed KV cache & U & 0.173 & 0.210 & 0.378 \\
Head argmax, input preparation, bridge & U & 0.088 & 0.092 & 0.123 \\
Add and RMSNorm & G & 0.353 & 0.372 & 0.426 \\
SiLU$\cdot$mul & G & 0.059 & 0.093 & 0.175 \\
\midrule
Busy & & 4.23 & 6.11 & 8.79 \\
Idle gaps & & 0.04 & 0.07 & 0.08 \\
Draft pass & & 4.27 & 6.18 & 8.87 \\
Kernel launches & & 347 & 472 & 472 \\
\bottomrule
\end{tabular}

\smallskip
\begin{tabular}{@{}rrrrrrrr@{}}
\toprule
$C$ & Draft pass & bf16 matrix products, with head & of which head & Attention & Norms & Activation & Other \\
\midrule
1 & 1.98 & 1.662 & 0.62 & 0.087 & 0.050 & 0.009 & 0.111 \\
8 & 2.13 & 1.746 & 0.63 & 0.111 & 0.053 & 0.012 & 0.171 \\
32 & 2.63 & 1.987 & 0.68 & 0.228 & 0.064 & 0.026 & 0.254 \\
\bottomrule
\end{tabular}
\end{table}

The quantized matrix products, the 8-bit activation quantization that the W8A8 copy needs and the output head take 74\%, 77\% and 68\% of the profiled draft pass of \uno{}-Half with 1, 8 and 32 requests.
Including the output head, a pass of \uno{}-Half reads about 7.55\,GB with the int4 copy (6.28\,GB plus 1.27\,GB for the fp8 head) and about 13.45\,GB with the W8A8 copy (12.18\,GB streamed, of a 12.70\,GB copy), against about 6.39\,GB for \dflash{}, whose 3.85\,GB of bf16 weights are read together with the 2.54\,GB bf16 output head of the verifier.
With one request, the two drafters thus read similar amounts of data per pass, and with many requests \uno{}-Half reads about twice as much. However, its draft takes more than twice as long even with one request (4.27 against 1.98\,ms), because its products also stream more slowly than those of \dflash{}.
The int4 products reach 2.23\,TB/s with one request, 46\% of the 4.8\,TB/s peak of the H200, and the W8A8 products 3.26\,TB/s with 8 requests and 2.81\,TB/s with 32, while the bf16 products of \dflash{} reach 3.3 to 4.1\,TB/s.
The head runs at 79\% of the peak with one request but at only 25\% with 32.
The operations that only the drafter of \uno{}-Half has take 0.67, 0.91 and 2.18\,ms: its GDN and convolution layers, its attention over the committed KV cache, and the bridge, the head argmax and the input preparation.
The bridge itself takes only 0.016 to 0.020\,ms, and the idle gaps between kernels add only 0.04 to 0.08\,ms per pass.
With two requests, the int4 copy drafts 32 rows, and the draft pass takes 5.68\,ms, because at 32 rows the int4 products fall back to a Marlin kernel without a tile configuration for programmatic dependent launch, which runs at 1.53\,TB/s, 32\% of the peak.
We did not profile 4 and 16 requests.

These numbers bound what a faster implementation of the parts that only \uno{}-Half has could buy, with the speculation table and $\tau$ fixed.
These parts are GDN, convolution, attention, norms, SiLU$\cdot$mul, the bridge, the head argmax, the input preparation and the idle gaps. With 32 requests, they also include the switch from the fp8 head to the bf16 head of the verifier, which \dflash{} already uses.
Even if all of them took no time, \uno{}-Half would save at most 1.11, 1.44 and 3.26\,ms per round with 1, 8 and 32 requests.
The savings that existing kernels and our earlier work can deliver are smaller, 0.50, 0.54 and 1.48\,ms.

The largest headroom is in the int4 products themselves.
With one request, they stream at 46\% of the peak bandwidth. At the 3.3--4.1\,TB/s of the bf16 products of \dflash{}, they would save 0.9--1.3\,ms per round, more than the 0.8\,ms per round that the chain of \uno{}-Half would have to save to match the chain of \dflash{}-SF with one request (3.6\% of its 22.0\,ms round, Table~\ref{tab:ratios}).
\dflash{} could gain from such a kernel only by quantizing its own drafter.
With one request, a faster int4 kernel could therefore close the gap between the chains. With many requests, \uno{}-Half reads about twice the bytes per pass, so the gap comes from the size of the drafter.

\section{Serving Stack and Reproducibility}
\label{app:protocol}
All H200 results use vLLM 0.30.0~\citep{kwon2023vllm} with our changes, PyTorch 2.13.0 with CUDA 13.0, and FlashAttention~3 for the attention layers of every system.
Table~\ref{tab:components} lists what each system receives.
In the main comparison, our drafters use the state-free verification, and \dflash{} and the MTP head use the stock verification of vLLM.
Every other verifier-side optimization is given to all systems or to none.
FlashInfer attention, which the tree verification of \uno{} cannot use, a tuned table of GEMM configurations and merged GDN input projections are given to none.
The attention kernel is FlashAttention, because the tree verification of \uno{} hooks into it.
FlashInfer gives \dflash{}-SF no measurable gain on the H200. In a screen with 8 and 32 requests, it changes its throughput by $-0.7\%$ and $+1.1\%$, inside the 3\% spread between runs.
The head-to-head runs and the round-cost probes use one physical H200.
The acceptance-length table and the ablations run on a second H200 with byte-identical code, kernels and model files.
Every paired ratio compares runs on the same GPU.
\begin{table}[htbp]
\caption{What each system receives in the H200 experiments of Section~\ref{sec:evaluation}. Every system runs the same build, the same bf16 verifier and the same attention kernel. The MTP head is the verifier's own one-layer multi-token prediction head, applied $k$ times per round. \dflash{}-SF and MTP-SF are \dflash{} and the MTP head with our state-free verification, which our served systems also use. Every other verifier-side optimization is given to every system or to none.}
\label{tab:components}
\centering\small
\begin{tabularx}{\linewidth}{@{}Yccccccc@{}}
\toprule
Component & AR & \dflash{} & \dflash{}-SF & MTP & MTP-SF & \uno{}-Full & \uno{}-Half \\
\midrule
bf16 verifier, FlashAttention~3 attention & yes & yes & yes & yes & yes & yes & yes \\
State-free verification and commit step (Section~\ref{sec:serving}) & --- & --- & yes & --- & yes & yes & yes \\
Stock vLLM verification & --- & yes & --- & yes & --- & --- & --- \\
Number of drafted tokens & --- & best $K$ & best $K$ & best $k$ & best $k$ & table & table \\
Sibling leaves with 1--2 requests & --- & --- & --- & --- & --- & yes & yes \\
Draft weights & --- & bf16 & bf16 & bf16 & bf16 & bf16 & int4 / W8A8 \\
Half depth with bridge, merged adapters & --- & --- & --- & --- & --- & --- & yes \\
FlashInfer attention, tuned GEMM table, merged GDN projections & --- & --- & --- & --- & --- & --- & --- \\
\bottomrule
\end{tabularx}
\end{table}

Table~\ref{tab:memory} gives the GPU memory of each system at engine start with 32 requests. It lists the memory allocated after loading, which includes the buffers of the speculative round, and the KV cache that fits in the rest.
\uno{}-Half allocates 23.18\,GB more than AR decoding.
Of this, 12.70\,GB is the W8A8 copy, 6.28\,GB the int4 copy, 1.28\,GB the fp8 output head, 0.05\,GB the bridge and 2.07\,GB the buffers of the speculative round.
The remaining 0.81\,GB holds the bf16 adapter matrices, which the merged drafter loads but never uses.
Even so, its KV cache holds 403k tokens, against 230k for \dflash{}, which uses more memory per cached token, about 272\,kB against 111\,kB for \uno{}-Half and 88\,kB for AR decoding.
The longest of the 192 prompts has 3,513 tokens, so 32 requests with the 256-token cap need at most about 121k tokens of KV cache, and the cache limits no system in our experiments. No run preempted a request.
\begin{table}[htbp]
\caption{GPU memory on one H200 at engine start, with up to 32 requests, a memory utilization of 0.85 and a maximum model length of 8,192. The second column is the memory allocated after loading, which includes the buffers of the speculative round, and the KV cache is the number of tokens that vLLM reports it can hold. Per cached token, the KV cache takes about 272\,kB for \dflash{}, 111\,kB for every \uno{} drafter and 88\,kB for AR decoding, so \dflash{} holds only 230k tokens although it allocates little memory. For the served \uno{}-Half, most of the 23.2\,GB over AR is two copies of its 32 layers, in int4 (6.3\,GB) for up to 32 draft rows and in W8A8 (12.7\,GB) above, plus an fp8 copy of the output head (1.3\,GB). The rest is the buffers of the speculative round (about 2.1\,GB with 32 requests), 0.81\,GB of adapter weights that our build still loads for an unused fallback path, and the bridge (0.05\,GB). With an engine for one request, it loads 76.68\,GB and holds 434k tokens. The bf16 \uno{}-Full computes with the verifier's own weights plus its adapters, while the bf16 \uno{}-Half keeps its own copy of its 32 merged layers. MTP-SF adds its one MTP layer and the records of the state-free verification, and it shares the embeddings and the output head with the verifier.}
\label{tab:memory}
\centering\small
\begin{tabular}{@{}lrrr@{}}
\toprule
System & Allocated after load (GB) & Over AR (GB) & KV cache (tokens) \\
\midrule
AR & 54.87 & --- & 783,506 \\
\dflash{} & 58.92 & +4.05 & 229,626 \\
\uno{}-Full, bf16 & 59.96 & +5.09 & 560,640 \\
\uno{}-Half, bf16 & 83.23 & +28.36 & 352,768 \\
\uno{}-Half, int4 / W8A8 (served) & 78.05 & +23.18 & 403,456 \\
MTP-SF & 55.88 & +1.01 & 424,203 \\
\bottomrule
\end{tabular}
\end{table}

Table~\ref{tab:manifest} maps the names in this paper to the names in our code and logs, and lists the hashes of the artifacts.
The checkpoints of both drafters are on Hugging Face, under the names in Table~\ref{tab:manifest}. Our serving stack, including our vLLM changes, is on GitHub at \url{https://github.com/ai-celeris/vllm-uno}.
\begin{table}[htbp]
\caption{Names and artifacts. The internal names appear in our code and logs. Hashes are the first eight hex digits of the SHA-256 of each file.}
\label{tab:manifest}
\centering\small
\begin{tabularx}{\linewidth}{@{}llY@{}}
\toprule
Paper name & Internal name & Artifact and hash \\
\midrule
Verifier & Qwen3.8-27B & Hugging Face revision \texttt{1d4bf0f2}, bf16 \\
\dflash{} & z-lab/Qwen3.8-27B-DFlash2 & revision \texttt{50307d4c}; weights \texttt{67fc76d6} \\
\uno{}-Full & arm 4, step 5,799 & adapter \texttt{8740ad8d} \\
gated half-depth drafter & J35G & adapter \texttt{11501b96}; bridge \texttt{fcbd6836}; int4 draft copy \texttt{5bd60305} \\
\uno{}-Half & M\_V1, served as UNO-H200 & adapter before the merge \texttt{7d19ce29}; bridge \texttt{d0a3ffff}; merged int4 GPTQ weights \texttt{e7b4b264} \\
Evaluation suite & shared set v1 & 1,055 prompts, \texttt{3f5582a1}; source suite at commit \texttt{40e89403} \\
Development prompts & dev48 & 48 prompts of the suite, seed 20261120 \\
Timing prompts & S192 & 192 prompts of the suite, seed 20261121 \\
\uno{}-Full training data & arm-4 blend & 742,400 sequences, \texttt{371c545f} \\
\uno{}-Half training data & conversion corpus, chunk 0 & 38,400 sequences, \texttt{19f06286} \\
\uno{}-Full checkpoint & & \texttt{Celeris-AI/Qwen3.8-27B-Uno-Full} on Hugging Face \\
\uno{}-Half checkpoints & & \texttt{Celeris-AI/Qwen3.8-27B-Uno-Half} in bf16, and \texttt{Celeris-AI/Qwen3.8-27B-Uno-Half-int4} with everything the served system loads \\
Serving stack & & \texttt{ai-celeris/vllm-uno} on GitHub, vLLM 0.30.0 with our changes \\
\bottomrule
\end{tabularx}
\end{table}

\FloatBarrier

\end{document}